%% file: main.tex
\documentclass[11pt,onecolumn,letterpaper]{article}
\input{sec/technical-report}

\title{Hook First, Play Real: Balancing Personalization and\\Gameplay Fidelity in Game Video Advertising}
\definecolor{projectpageblue}{HTML}{17659A}
\newcommand{\reportaffilmark}[1]{\textsuperscript{\textcolor{reportlink}{#1}}}
\newcommand{\reportauthorblock}[3]{%
  {\normalsize\bfseries\setlength{\baselineskip}{14pt} #1\\#2\par}%
  \vspace{3pt}%
  {\footnotesize\color{reportmuted} #3\par}%
  \vspace{3pt}%
  {\footnotesize\hypersetup{urlcolor=projectpageblue}\color{projectpageblue}Project page: \href{https://ruoxuanxia.github.io/GameHook/}{ruoxuanxia.github.io/GameHook/}\par}%
}
\author{\reportauthorblock
  {{Ruoxuan~Xia\reportaffilmark{1,2}}\quad {Yiyan~Xu\reportaffilmark{1}}\quad {Xinting~Hu\reportaffilmark{1}}\quad {Xiaoyou~ZHOU\reportaffilmark{2}}\quad {Jiayi~Lyu\reportaffilmark{3}}\quad {Haodong~Chen\reportaffilmark{2}}}
  {{Wei~Jiang\reportaffilmark{2}}\quad {Jiaming~Zhang\reportaffilmark{2}}\quad {Liu~Zhaojie\reportaffilmark{2}}\quad {Wenwu~Ou\reportaffilmark{2}}\quad {Wenjie~Wang\reportaffilmark{1}}\quad {Fuli~Feng\reportaffilmark{1}}}
  {\reportaffilmark{1}University of Science and Technology of China\quad \reportaffilmark{2}Kuaishou Technology\quad \reportaffilmark{3}National University of Singapore}%
}
\begin{document}
\maketitle
\input{sec/0_abstract}
\input{figures/intro}    
\input{sec/1_intro}
\input{sec/4_related}

\input{sec/2_method}

\input{sec/3_exp}

\Needspace{11\baselineskip}
\input{sec/5_conclusion}
{    
\small
\addtolength{\bibsep}{-1pt}
\bibliographystyle{ieeenat_fullname}    
\bibliography{main}
}
\input{sec/X_suppl}
\end{document}

%% file: sec/technical-report.tex
\ifdefined\pdfminorversion
\fi
\usepackage[letterpaper,top=0.72in,bottom=0.82in,left=0.82in,right=0.82in]{geometry}
\usepackage[T1]{fontenc}
\usepackage{times}
\usepackage[scaled=.94]{helvet}
\usepackage{microtype}
\usepackage{graphicx,float,placeins}
\usepackage[dvipsnames]{xcolor}
\usepackage{amsmath,amssymb}
\usepackage{booktabs,multirow}
\usepackage[numbers,sort&compress]{natbib}
\usepackage[font=small,labelfont={bf,sf},labelsep=period]{caption}
\usepackage[font=footnotesize,skip=3pt,subrefformat=parens]{subcaption}
\newcommand{\reporttableformat}{%
  \small
  \setlength{\tabcolsep}{6pt}%
  \renewcommand{\arraystretch}{1.16}%
}
\usepackage[shortlabels,inline]{enumitem}
\usepackage[hyphens]{url}
\usepackage{xspace}
\usepackage{titlesec}
\usepackage{needspace}
\usepackage{tcolorbox}
\usepackage{tikz}
\definecolor{reportink}{HTML}{19242B}
\definecolor{reportmuted}{HTML}{4F5C63}
\definecolor{reportline}{HTML}{CFD6D8}
\definecolor{reportpaper}{HTML}{F7FAFC}
\definecolor{reportabstractline}{HTML}{A3B8CC}
\definecolor{reportpanel}{HTML}{F6F8F8}
\definecolor{reportlink}{HTML}{31586A}
\usepackage[breaklinks,colorlinks,allcolors=reportlink]{hyperref}
\titleformat{\section}{\normalfont\sffamily\Large\bfseries\color{reportink}}
  {\thesection}{.7em}{}
\titleformat{\subsection}{\normalfont\sffamily\large\bfseries\color{reportink}}
  {\thesubsection}{.65em}{}
\titleformat{\subsubsection}{\normalfont\sffamily\normalsize\bfseries\color{reportink}}
  {\thesubsubsection}{.6em}{}
\titleformat{\paragraph}[runin]{\normalfont\normalsize\bfseries\color{reportink}}
  {\theparagraph}{.5em}{}
\titlespacing*{\section}{0pt}{17pt plus 3pt minus 2pt}{7pt}
\titlespacing*{\subsection}{0pt}{12pt plus 2pt minus 1pt}{5pt}
\titlespacing*{\subsubsection}{0pt}{10pt plus 2pt minus 1pt}{4pt}
\titlespacing*{\paragraph}{0pt}{10pt plus 2pt minus 1pt}{.55em}
\setlist[itemize,enumerate]{leftmargin=*,itemsep=2pt,topsep=3pt}
\makeatletter
\DeclareRobustCommand\onedot{\futurelet\@let@token\@onedot}
\def\@onedot{\ifx\@let@token.\else.\null\fi\xspace}
\newcommand{\eg}{\emph{e.g}\onedot}
\newcommand{\reporttitle}{}
\let\reportsettitle\title
\renewcommand{\title}[1]{\reportsettitle{#1}\gdef\reporttitle{#1}}
\newcommand{\reportlogo}[3]{%  
\IfFileExists{#1}{\raisebox{-.5\height}{\includegraphics[height=#2]{#1}}}{\textsf{#3}}%
}
\renewcommand{\maketitle}{%
  \begingroup
  \setlength{\parskip}{0pt}%
  \noindent
  \reportlogo{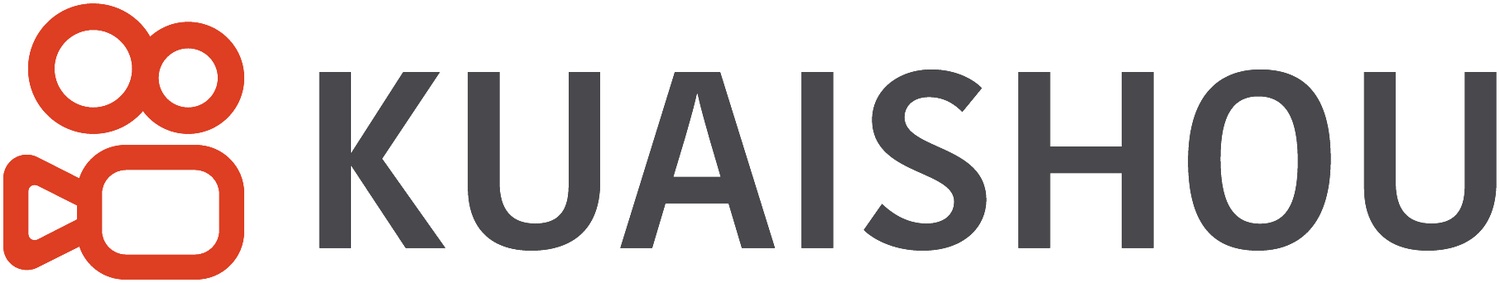}{22pt}{Kuaishou}\hfill%
  \raisebox{0pt}[16pt][16pt]{\reportlogo{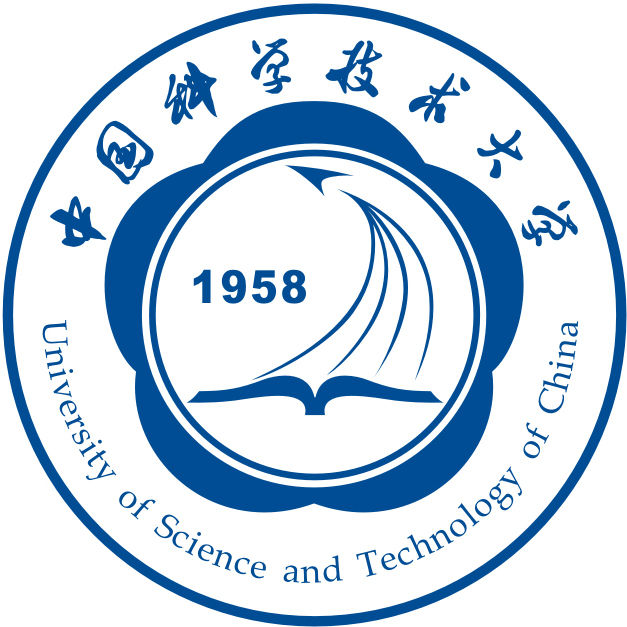}{36pt}{USTC}}\hspace{14pt}%
  \reportlogo{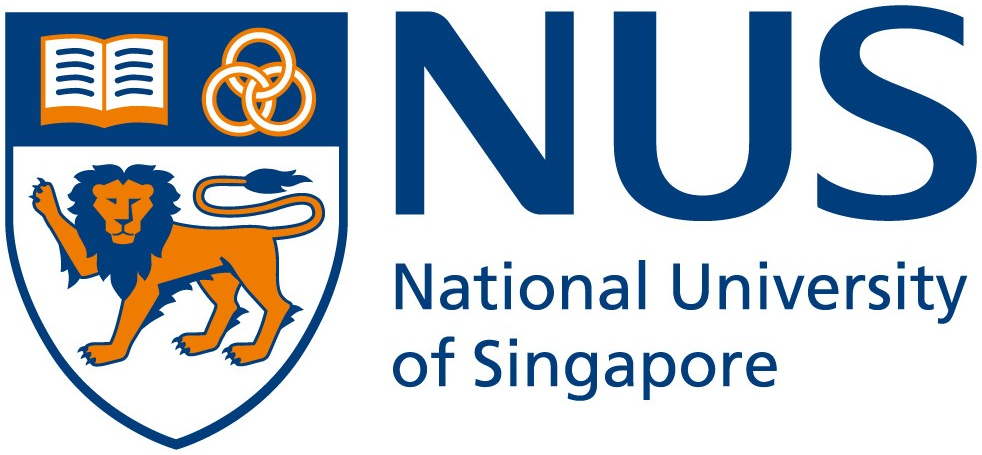}{29pt}{NUS}\par
  \vspace{9pt}%
  {\color{reportline}\hrule height .65pt}%
  \vspace{12pt}%
  {\raggedright\sffamily\bfseries\color{reportink}%
   \fontsize{20.5}{25}\selectfont\@title\par}%
  \vspace{9pt}%
  {\color{reportline}\hrule height .45pt}%
  \vspace{8pt}%
  {\centering\sffamily\color{reportink}\@author\par}%
  \vspace{8pt}%
  \endgroup
}
\newcommand{\ps@report}{%
  \let\@oddhead\@empty
  \let\@evenhead\@empty
  \def\@oddfoot{\hfil{\sffamily\footnotesize\color{reportmuted}\thepage}\hfil}%
  \let\@evenfoot\@oddfoot
}
\makeatother
\renewenvironment{abstract}{%
  \begin{tcolorbox}[colback=reportpaper,colframe=reportabstractline,boxrule=.6pt,
    arc=2mm,left=11pt,right=11pt,top=8pt,bottom=8pt,before skip=0pt,after skip=11pt]
  {\centering\sffamily\bfseries\color{reportlink}\abstractname\par}
  \vspace{5pt}\small\ignorespaces
}{\end{tcolorbox}}

\newcommand{\reportappendixheading}{%
  \enlargethispage{-32pt}%
  {\raggedright\sffamily\LARGE\bfseries\color{reportink}\raisebox{4pt}[\height][\depth]{Appendix}\par}%
}

%% file: sec/0_abstract.tex
\begin{abstract}
Game video advertising plays an important role in attracting potential players on short-video platforms. Existing rule-based editing approaches preserve gameplay fidelity but offer limited personalization and diversity, whereas directly generating video ads may introduce hallucinated game visuals and mechanics, potentially misleading users. To balance these objectives, we introduce a hybrid generation paradigm that combines personalized generative hooks with authentic gameplay footage, enabling engaging, interest-aligned advertising without compromising gameplay fidelity. To achieve this, we propose \textsc{GameHook}, a hook-centric multi-agent framework that coordinates personalized hook generation and its seamless integration with authentic gameplay. Specifically, \textsc{GameHook} models user preferences at the group level and employs specialized agents to jointly plan ad narratives, generate and refine personalized hooks, and compose coherent audiovisual ads grounded in real gameplay. Furthermore, we develop a two-stage optimization strategy that combines supervised fine-tuning for personalized hook planning with reinforcement learning guided by a reward model trained on 14 million real-world user interaction records. 
Real-world online A/B experiments demonstrate significant improvements in advertising engagement and game participation, validating the effectiveness of \textsc{GameHook} at industrial scale.
\end{abstract}

%% file: figures/intro.tex
\begin{center}
\includegraphics[width=0.9\textwidth]{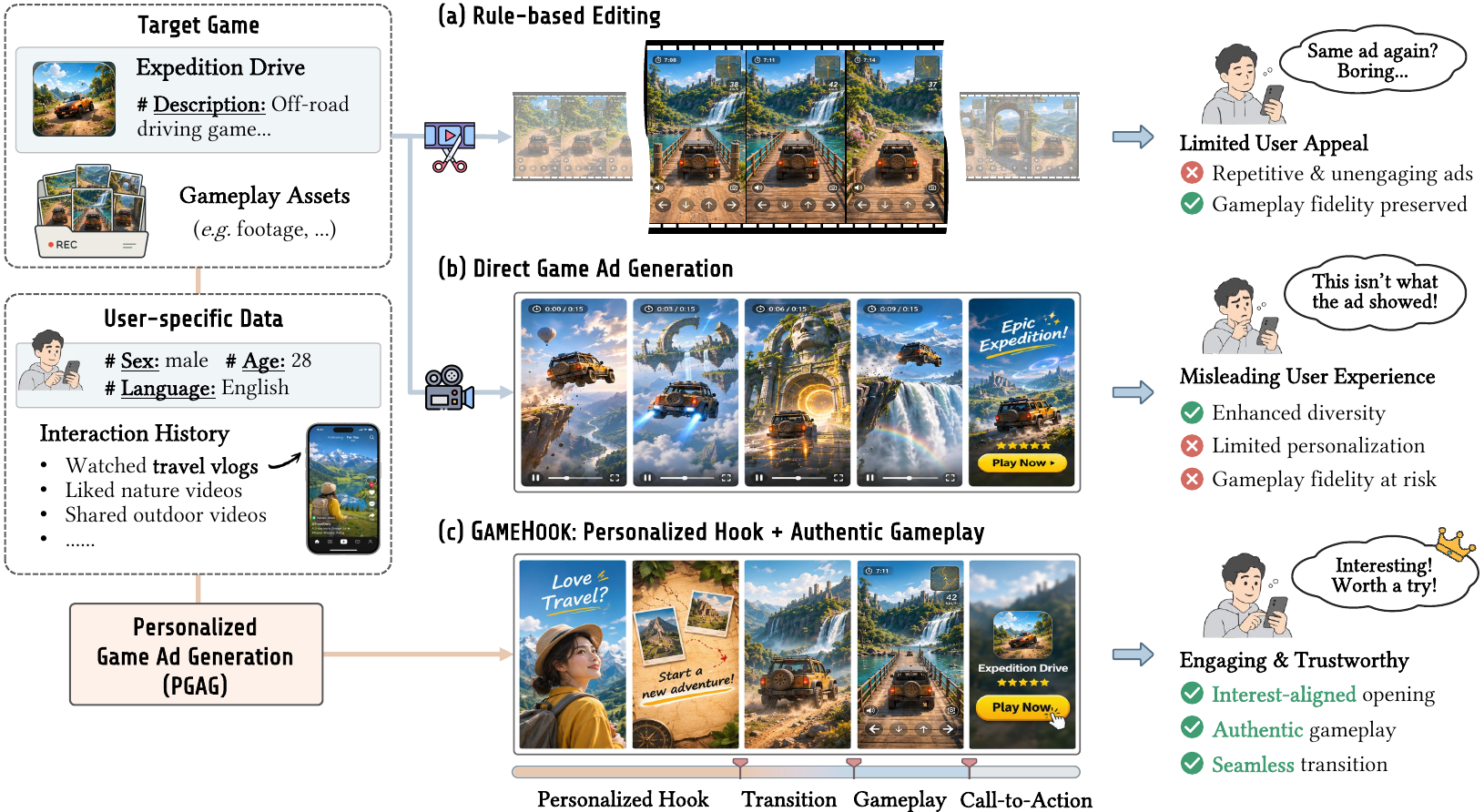}
\captionsetup{hypcap=false}
\captionof{figure}{\textbf{Comparison of three game video advertising paradigms.} (a) Rule-based editing preserves gameplay fidelity but offers limited personalization and diversity. (b) Direct game ad generation enhances content diversity but lacks personalization and risks compromising gameplay fidelity. (c) Our proposed \textbf{\textsc{GameHook}} combines personalized generative hooks with authentic gameplay footage, enabling diverse, interest-aligned advertising while preserving gameplay fidelity.}
\captionsetup{hypcap=true}
\label{fig:intro}
\end{center}
\vspace{2pt}

%% file: sec/1_intro.tex
\newgeometry{top=.45in,bottom=.57in,left=.82in,right=.82in,footskip=20pt}
\section{Introduction}
\label{sec:intro}

{\looseness=-1\spaceskip=.22em plus .12em minus .12em\relax
Game video advertising aims to connect potential players with relevant games through engaging video ads, serving as a crucial channel for game discovery and user acquisition on short-video platforms~\cite{salminen2024engagement,ashouri2025effect}. Effective ads must satisfy two fundamental objectives: 1) \textbf{\textit{Personalization}}, aligning ads with user preferences to enhance engagement~\cite{yeo2025persuasive}; and 2) \textbf{\textit{Gameplay Fidelity}}, faithfully representing the target game's visual appearance and mechanics.\par}

Conventional game advertising has largely relied on rule-based production paradigm~\cite{qian2025vc}. As illustrated in Figure~\ref{fig:intro}(a), promotional assets (\eg gameplay footage) are edited under pre-defined rules to produce candidate ads, which are then selected based on user preferences. While rule-based editing helps preserve gameplay fidelity, it limits ad personalization and diversity, making it difficult to accommodate heterogeneous user preferences. 
Recent advances in video generation have enabled direct synthesis of high-quality game video ads~\cite{seedance2,minimax2026h3,team2025kling,wan3_2026}, offering greater content diversity beyond predefined assets (Figure~\ref{fig:intro}(b)). However, greater diversity does not necessarily ensure alignment with user preferences~\cite{xu2026nextads,cheng2026recommendation}. More importantly, generated videos may hallucinate or distort the game's visual appearance and mechanics~\cite{zheng2025vbench}, potentially misleading users and undermining their trust~\cite{moradzadeh2024wow}.

To reconcile personalization and gameplay fidelity, we propose a hybrid generation paradigm for Personalized Game Ad Generation (PGAG) that combines personalized generative hooks with authentic gameplay footage, as illustrated in Figure~\ref{fig:intro}(c). As the opening segment of a video ad, a hook serves to capture users' attention through interest-aligned storytelling~\cite{thomas2024narrative,salminen2024engagement}, while authentic gameplay footage faithfully conveys the game's appearance and mechanics~\cite{glaser2022don}. By personalizing the hook while preserving authentic gameplay, this paradigm enables flexible ad generation without compromising gameplay fidelity.

In this light, we propose \textbf{\textsc{GameHook}}, a hook-centric multi-agent framework for PGAG that orchestrates personalized hook generation and its seamless integration with authentic gameplay footage. 
To support scalable personalization and gameplay fidelity, \textsc{GameHook} models user preferences at the group level and constructs a semantically annotated gameplay footage library. Three specialized agents then collaborate to coordinate the personalized generation process: 1) \textit{Planning Agent} jointly plans the personalized hook, gameplay presentation, and their transition through a structured ad script; 2) \textit{Hook Agent} follows this script to iteratively generate, verify, and refine the personalized hook; and 3) \textit{Composition Agent} synchronizes audiovisual elements according to the script to seamlessly integrate the hook with authentic gameplay footage.

To enhance the generation quality and advertising engagement of personalized game ads, we develop a two-stage optimization strategy. In Stage I, we perform supervised fine-tuning (SFT) on high-quality training data constructed using GPT-5.6 Sol~\cite{openai_gpt56_sol}, equipping the model with an initial capability for personalized game ad planning. In Stage II, we deploy GPT-generated ads on a short-video platform and collect 14 million real-world user interaction records to train a user-conditioned reward model for estimating online advertising effectiveness. Guided by this reward model, We further optimize the planning policy toward improved engagement and conversion through Group Relative Policy Optimization (GRPO)~\cite{deepseekmath}.
In online A/B experiment, \textsc{GameHook} achieves significant improvements of 6.74\% in Effective View Rate (EVR) and 3.57\% in Click-Through Rate (CTR). Beyond advertising engagement, it also increases the daily active users of the advertised games by 1.86\% and returning game devices by 5.76\%, demonstrating its positive impact on actual game participation.

Our main contributions are summarized as follows:
\begin{itemize}
    \item We introduce a novel hybrid generation paradigm for PGAG that reconciles personalization and gameplay fidelity by combining personalized generative hooks with authentic gameplay footage.

    \item We propose \textsc{GameHook}, a hook-centric multi-agent framework that orchestrates planning, generation, and audiovisual composition to seamlessly integrate personalized hooks with authentic gameplay footage.

    \item We develop a feedback-driven optimization strategy that leverages 14 million real-world user interaction records to guide personalized game ad planning toward improved advertising engagement and conversion.

    \item Real-world online experiments demonstrate the effectiveness of \textsc{GameHook} at industrial scale, with significant gains in advertising performance and game activity. We plan to release our code, checkpoints, and an \textit{industrial-scale dataset} of anonymized user profiles, interaction records, and generated ads to facilitate future~research.
\end{itemize}

\restoregeometry

%% file: sec/4_related.tex
\section{Related Work}
\label{sec:related_work}

\paragraph{Personalized Video Ad Generation.}
PGAG requires aligning advertising content with user preferences while preserving gameplay fidelity. Recent works, such as NextAds~\cite{xu2026nextads} and RaG~\cite{cheng2026recommendation}, leverage user preferences to guide video ad generation through structured planning and semantic conditioning, respectively.
A field experiment further demonstrated the effectiveness
of GenAI-based personalized video ads in improving
user engagement~\cite{kapoor2025frontiers}, while Co-Director~\cite{song2026co} and Narrative Weaver~\cite{yao2026narrative} explore structured narrative planning and coherent visual storytelling. However, these approaches do not explicitly address gameplay fidelity, risking inconsistencies between the generated ads and actual gameplay visuals and mechanics.

Alongside generative approaches, advances in automated video editing have enabled more flexible ad production beyond conventional rule-based editing. VC-LLM~\cite{qian2025vc} and AutoCut~\cite{zhou2026autocut} leverage multimodal understanding for clip selection and video editing, while Tree-of-AdEditor~\cite{ijcai2025p968} and HIVE~\cite{wang2025long} enhance content organization through narrative reasoning and highlight selection. Synchronized Video Storytelling~\cite{yang2024synchronized} explores narration generation guided by structured storylines, and AdShot~\cite{xie2026adshot} introduces a benchmark for ad video clipping. Despite greater editing flexibility, these approaches primarily focus on existing footage, leaving the integration of personalized generative content with authentic gameplay underexplored.

\paragraph{Feedback-Driven Ad Content Optimization.}
For personalized game advertising, alignment with user interests does not necessarily translate into higher engagement or game-entry conversion, motivating the use of real-world feedback to optimize advertising effectiveness. CREATER~\cite{wei2022creater} leverages click feedback and contrastive learning to improve advertising text, while AdLlama~\cite{jiang2025improving} employs reward-guided reinforcement learning based on historical click-through rates. For image advertising, CAIG~\cite{chen2025ctrdrivenadvertisingimagegeneration} introduces click-based reward learning, while OSMF~\cite{lu2026sizefitsaligningdiverse} models group-wise click preferences. 

More recently, feedback-driven optimization has been extended to video advertising. AgenticGen~\cite{bu2026AgenticGen} optimizes strategy selection and draft generation using performance and quality rewards, while RaG~\cite{cheng2026recommendation} incorporates reward-based optimization into personalized video generation. In contrast, \textsc{GameHook} focuses on optimizing ad planning before video rendering, leveraging a user-conditioned reward model trained on real-world interactions to guide personalized script generation.

%% file: sec/2_method.tex
\Needspace{7\baselineskip}
\section{\textbf{\textsc{GameHook}}}
\label{sec:method}
As illustrated in Figure~\ref{fig:overview}, \textsc{GameHook} consists of two key components: 1) \textit{hook-centric multi-agent framework} (Section~\ref{sec:ad_generation}), which integrates group-level preference modeling, gameplay grounding, and multi-agent generation to produce personalized hooks and seamlessly combine them with authentic gameplay footage; and 2) \textit{feedback-driven planning optimization} (Section~\ref{sec:planning_optimization}), which leverages real-world user feedback to refine ad planning toward improved advertising effectiveness and viewing engagement.

\input{figures/overview}

\subsection{Hook-Centric Multi-Agent Framework}
\label{sec:ad_generation}
To support scalable personalization while preserving gameplay fidelity, \textsc{GameHook} incorporates both user preferences and authentic gameplay assets into the ad generation process. Specifically, group-level preference modeling derives shared group profiles from user-specific data, while gameplay grounding constructs a semantically annotated gameplay footage library. The resulting group profiles and gameplay context jointly inform multi-agent game ad generation, enabling personalized hook generation and its seamless integration with authentic gameplay footage.

\Needspace{6\baselineskip}
\subsubsection{Group-level Preference Modeling}
At industrial scale, serving tens of millions of users with individually personalized game ads incurs substantial generation costs, making per-user generation economically impractical. We therefore adopt group-level preference modeling to strike a practical balance between personalization and generation cost, enabling personalized ads to be reused across users with similar interests.

\begin{itemize}
    \item \textbf{User profiling.}
    Given user-specific data, including demographic attributes (\eg, age, gender, and preferred language) and video interaction history (\eg, views, likes, and shares), we employ an internal user profiling model to infer user preferences. Each user profile comprises a set of interest topics, each paired with a textual description capturing the user's preferences within that topic.

    \item  \textbf{User grouping.}
    Given active user profiles, we encode each interest topic with its corresponding description using Qwen3-Embedding-0.6B~\cite{qwen3_embedding}, followed by PCA-based dimensionality reduction and HDBSCAN~\cite{mcinnes2017hdbscan} clustering to obtain $N$ preference groups. Each user may belong to multiple groups, allowing diverse interests to be represented across different preference groups~\cite{li2019multi,cen2020controllable}. For each group $k$, we employ a Large Language Model (LLM) to summarize the associated preference descriptions into a group-level preference profile $p_k$.
\end{itemize}

\subsubsection{Gameplay Grounding}
To ground personalized ad generation in authentic gameplay, for each target game, we employ a Multimodal Large Language Model (MLLM) to analyze extensive gameplay recordings provided by game developers, identifying salient and engaging segments and generating corresponding semantic descriptions. These segments and descriptions are then organized into a gameplay footage library to support personalized hook planning and seamless transitions while preserving gameplay fidelity.

\subsubsection{Multi-Agent Game Ad Generation}
To coordinate personalized hook generation and its integration with authentic gameplay, we incorporate three specialized agents as depicted in Figure~\ref{fig:overview}(a): 1) the \textit{Planning Agent} jointly plans the personalized hook, gameplay presentation, and their transition through a structured ad script; 2) the \textit{Hook Agent} follows this script to iteratively generate, verify, and refine the personalized hook; and 3) the \textit{Composition Agent} coordinates audiovisual elements to seamlessly integrate the hook with authentic gameplay footage.

\paragraph{Planning Agent.}
Given a group preference profile $p_k$, target game information $g$ (\eg, name, category, and synopsis), and gameplay footage library $\mathcal{G}$, the Planning Agent selects the most suitable gameplay footage and uses it as a grounding reference to jointly plan the personalized hook, gameplay presentation, and their transition:
\begin{equation}
x=(p_k,g,\mathcal{G}), \quad y\sim\pi_\theta(\cdot\mid x),
\end{equation}
where $\pi_\theta$ denotes the planning policy. The resulting structured ad script $y$ specifies the selected gameplay footage and outlines a personalized hook narrative informed by group preferences and game information. It further defines the temporal arrangement of the hook, transition, and gameplay footage, along with voiceover, audiovisual guidance, and Call-to-Action (CTA) content to coordinate subsequent generation and composition.

\paragraph{Hook Agent.}
Given the structured ad script and selected gameplay footage, the Hook Agent iteratively generates and refines personalized hooks through a \textit{generation–verification–refinement} loop~\cite{long2026vista,xu2026nextads}. Following the shot-level specifications in the script, the agent generates a candidate hook, which is evaluated along two dimensions:
1) \textbf{\textit{script alignment}}, whether the generated hook faithfully reflects the planned narrative and key actions;
2) \textbf{\textit{visual consistency}}, whether game-related visual elements are consistent with the selected gameplay footage and whether the hook's ending frames maintain visual continuity with the footage's opening frames. Based on the verification results, the agent identifies unmet requirements and affected shots, guiding iterative refinement of the corresponding generation instructions while preserving the narrative and transition requirements specified in the script. This iterative process operates within a predefined generation budget.

\paragraph{Composition Agent.} 
Guided by the structured ad script, the Composition Agent integrates the generated personalized hook with the selected gameplay footage, adapting the transition between the two segments and adjusting the pacing to maintain narrative continuity. To ensure audiovisual coherence, it synthesizes gameplay narration using speech from the generated hook as a voice reference and synchronizes audiovisual elements according to the timestamps specified in the script. Moreover, it aligns the CTA styling with the personalized hook to maintain visual consistency throughout the final game ad.

\subsection{Feedback-Driven Planning Optimization}
\label{sec:planning_optimization}
While personalization and gameplay fidelity are essential for game video advertising, they do not necessarily translate into advertising effectiveness in real-world deployment. To bridge this gap, we introduce a feedback-driven optimization strategy that leverages real-world user feedback to improve ad planning. Specifically, we first establish initial planning capabilities through SFT and subsequently refine the planning policy through GRPO guided by a reward model trained on online user interactions.

\paragraph{Supervised Policy Initialization.}
To establish initial ad planning capabilities, we first instantiate the Planning Agent with GPT-5.6 Sol~\cite{openai_gpt56_sol} as its backbone to construct supervised training data comprising planning inputs and corresponding structured ad scripts. We then adopt Qwen3-VL~\cite{qwen3_vl} as the trainable backbone and perform SFT on the constructed data to initialize the planning policy.

\input{figures/reward_model}

\Needspace{8\baselineskip}
\paragraph{User-Conditioned Reward Modeling.}
Directly optimizing the planning policy through online user feedback requires repeatedly deploying generated ads, which incurs substantial costs and risks exposing users to low-quality content. Therefore, we develop an offline User-conditioned Reward Model (URM) to estimate user responses to candidate ad scripts, enabling efficient policy optimization and script evaluation without repeated online deployment. Moreover, while group-level preference modeling enables scalable ad generation, individual users within the same group may exhibit different responses to identical ads. We therefore model user feedback at the individual level to capture fine-grained user–ad interactions~\cite{zhou2018deep}.

As shown in Figure~\ref{fig:reward_model}, the URM employs a shared frozen encoder to extract representations of individual user interests and ad content, comprising the structured ad script and associated game information. The resulting embedding are aggregated into user and ad representations, respectively, and subsequently fused to predict user-specific click and effective-view probabilities, denoted by $\hat p_{\mathrm{click}}$ and $\hat p_{\mathrm{ev}}$. We deploy ads generated using the GPT-5.6 Sol-based Planning Agent on a short-video platform, collecting 14 million user interaction records containing click and effective-view feedback.

\Needspace{6\baselineskip}
The URM is then optimized using a weighted Binary Cross-Entropy (BCE) objective:
\begin{equation}
\begin{aligned}
& \mathcal{L}_{\mathrm{URM}}
= \mathcal{L}_{\mathrm{BCE}}(\hat p_{\mathrm{click}},y_{\mathrm{click}})
+\lambda\,\mathcal{L}_{\mathrm{BCE}}(\hat p_{\mathrm{ev}},y_{\mathrm{ev}}),\\
& \mathcal{L}_{\mathrm{BCE}}(\hat p,y)
= -\big[y\log\hat p+(1-y)\log(1-\hat p)\big],
\end{aligned}
\label{eq:reward_model_loss}
\end{equation}
where $y_{\mathrm{click}},y_{\mathrm{ev}}\in\{0,1\}$ denote the observed click and effective-view labels, respectively, and $\lambda$ controls the relative weight of the effective-view loss.

\Needspace{11\baselineskip}
\paragraph{Reward-Guided Policy Optimization.}
To further improve advertising effectiveness, we refine the planning policy through GRPO~\cite{deepseekmath}, guided by rewards derived from URM-predicted user feedback. Specifically, the reward incorporates predicted click and effective-view probabilities, subject to validity checks for component completeness, timestamp consistency, and gameplay relevance, with details provided in Appendix~\ref{sec:supp-grpo-validity}. Formally, the reward is defined as:
\begin{equation}
R(y)=
\begin{cases}
0, & H(y)=0, \\[4pt]
\dfrac{\hat p_{\mathrm{click}}(y)+\hat p_{\mathrm{ev}}(y)}{2},
& H(y)=1,
\end{cases}
\label{eq:policy_reward}
\end{equation}
where $H(y)\in\{0,1\}$ indicates whether all validity constraints are satisfied. For each candidate script $y$, $\hat p_{\mathrm{click}}(y)$ and $\hat p_{\mathrm{ev}}(y)$ are the URM's predicted click and effective-view probabilities for the target game, each averaged over users sampled from the corresponding preference group.

For each planning input $x$, we sample $G$ candidate scripts $\{y_i\}_{i=1}^{G}$ from the old policy $\pi_{\theta_{\mathrm{old}}}(\cdot\mid x)$ and compute group-relative advantages by normalizing the rewards:
\begin{equation}
\hat A_i =
\frac{R(y_i)-\bar R}
{\operatorname{Std}(\{R(y_j)\}_{j=1}^{G})+\delta},
\label{eq:grpo_advantage}
\end{equation}
where $\bar R = \frac{1}{G}\sum_{j=1}^{G}R(y_j)$ and $\delta>0$ ensures numerical stability.
The resulting advantages are used to optimize the planning policy through the standard GRPO objective:
\begin{equation}
\begin{aligned}
&\mathcal J_{\mathrm{GRPO}}(\theta)
=\mathbb E_{x,\{y_i\}}\!\Bigl[
\frac{1}{G}\sum_{i=1}^{G}
\frac{1}{|y_i|}\sum_{t=1}^{|y_i|}
\bigl\{\min\!\bigl(\rho_{i,t}\hat A_i, \\[-2pt]
&\hphantom{\mathcal J_{\mathrm{GRPO}}(\theta)={}}\operatorname{clip}(\rho_{i,t},1-\epsilon,1+\epsilon)\hat A_i
\bigr)-\beta D_{\mathrm{KL}}^{i,t}
\bigr\}\Bigr],
\end{aligned}
\label{eq:grpo_objective}
\end{equation}
with the token-level probability ratio
\[
\rho_{i,t}=
\frac{\pi_\theta(y_{i,t}\mid x,y_{i,<t})}
{\pi_{\theta_{\mathrm{old}}}(y_{i,t}\mid x,y_{i,<t})}.
\]
Here, $\epsilon$ is the clipping threshold, and $\beta$
weights the token-wise KL divergence $D_{\mathrm{KL}}^{i,t}$
from $\pi_\theta$ to reference policy $\pi_{\mathrm{ref}}$.
The reward model remains fixed and reward predictions operate on scripts without
rendering candidate videos.

%% file: figures/overview.tex
\begin{figure}[!t]
\centering
\includegraphics[width=\textwidth]{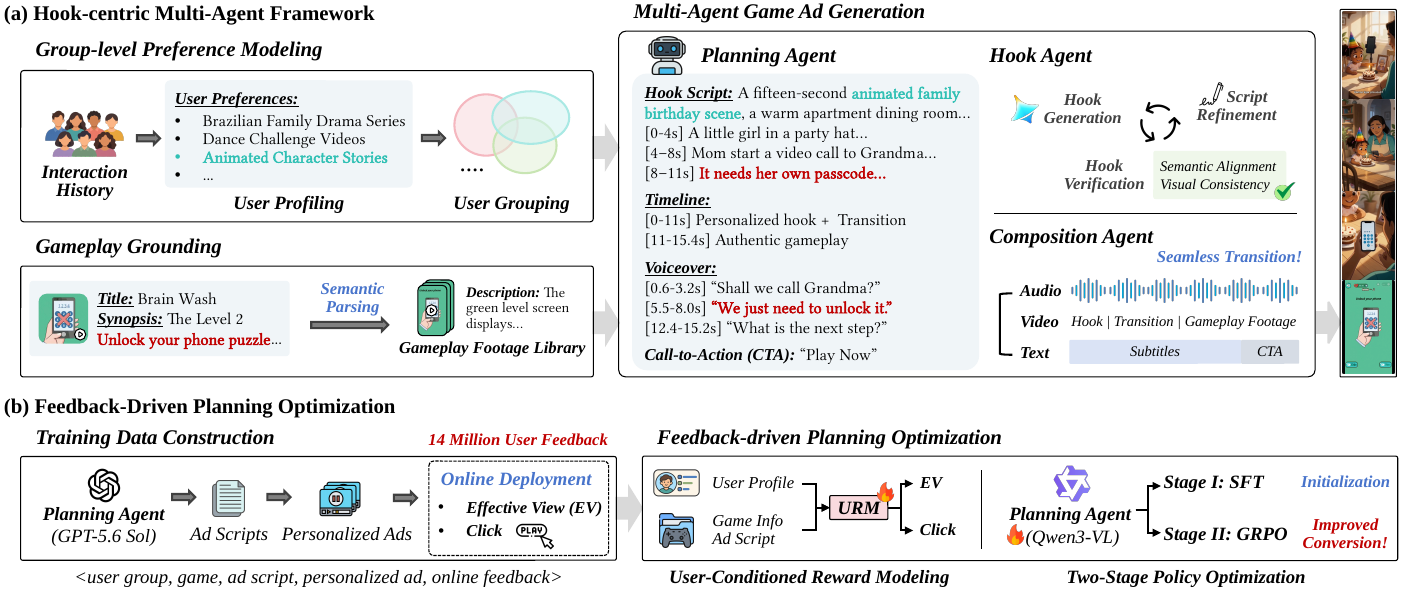}
\caption{\textbf{Overview of \textsc{GameHook}.} (a) \textit{Hook-Centric Multi-Agent Framework}: Given group-level user preferences and grounded gameplay information, the Planning Agent produces a structured ad script that jointly coordinates personalized hook generation, gameplay presentation, and their transition. The Hook Agent iteratively generates and refines the personalized hook through a generation–verification–refinement loop, while the Composition Agent synchronizes audio and visual elements to seamlessly integrate the hook with gameplay footage. (b) \textit{Feedback-Driven Planning Optimization}: We initialize the Planning Agent through SFT and further optimize ad effectiveness with GRPO, guided by a user-conditioned reward model trained on 14 million real-world user interaction records.}
\label{fig:overview}
\end{figure}

%% file: figures/reward_model.tex
\begin{figure}[t]
\centering
\includegraphics[width=0.50\linewidth]{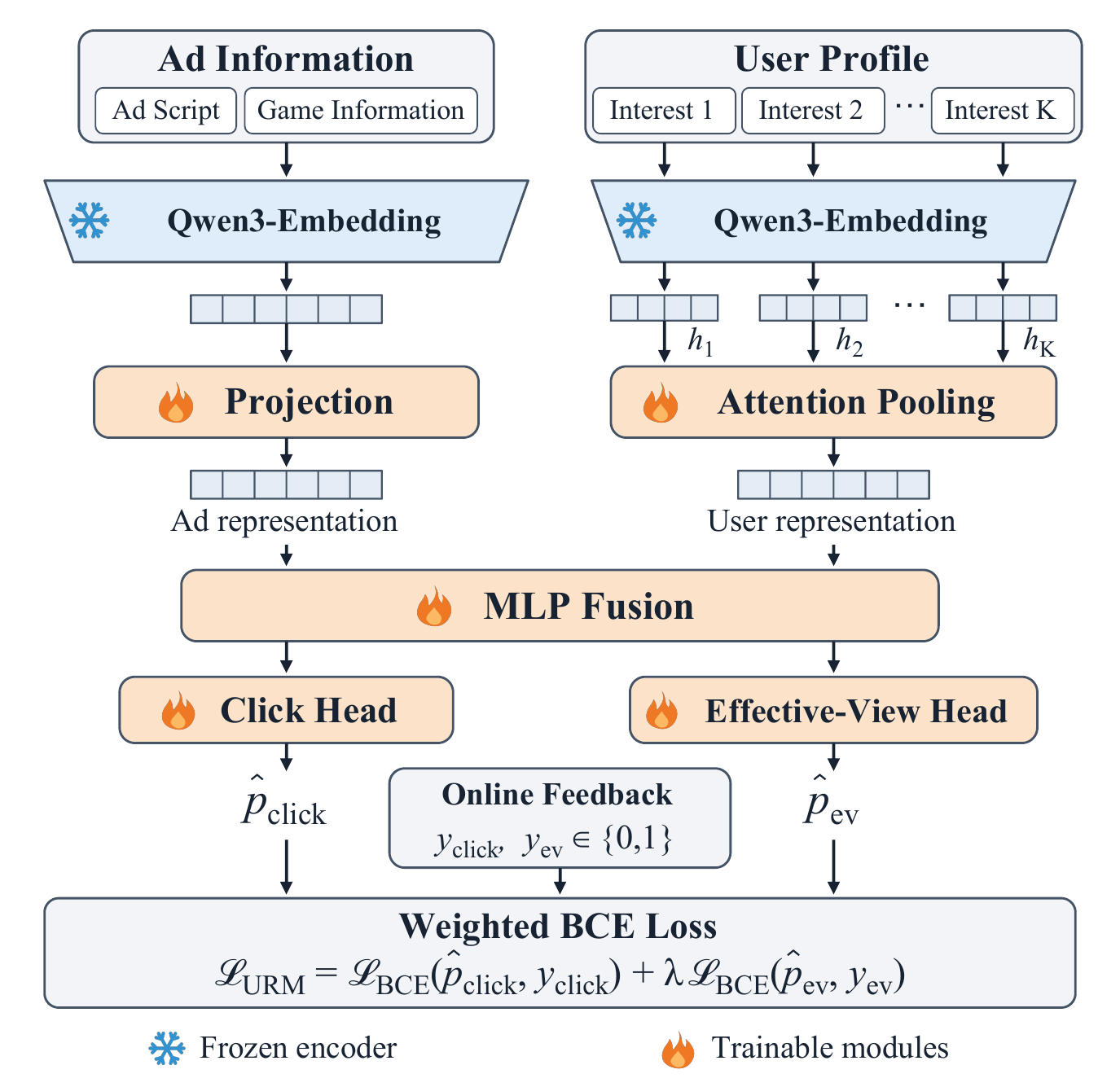}
\caption{\textbf{User-conditioned reward model.} The model predicts click and effective-view probabilities from user profiles and ad information, supervised by online feedback.} 
\label{fig:reward_model}
\end{figure}

%% file: sec/3_exp.tex
\section{Experiments}
\label{sec:exp}

\subsection{Experimental Setup}
\label{sec:exp_details}
\paragraph{Datasets.}
For URM training and evaluation, we use approximately 14 million user interaction records collected from real-world ad delivery on a short-video platform, including click and effective-view feedback. We split the dataset into training, validation, and test sets at an approximate ratio of 70:15:15, ensuring that all interactions associated with the same combination of group profile and target game remain in a single split. This setting enables evaluation on unseen combinations of group profiles and games. Appendix~\ref{sec:supp-urm-training} describes the data split in more detail.

\paragraph{Implementation Details.}
The Hook Agent employs Seedance 2.0~\cite{seedance2} for hook generation and GPT-5.6 Sol for verification and instruction refinement. The Composition Agent uses Qwen3-TTS-12Hz-1.7B-Base~\cite{qwen3_tts} for gameplay narration synthesis, along with FFmpeg and OpenCV for video transitions, subtitle overlays, and audiovisual composition. GPT-5.6 Sol also supports group preference summarization and gameplay footage library construction. For planning policy optimization, we perform SFT using
LoRA ($r=16$, $\alpha=32$) and the AdamW optimizer
at a learning rate of $2\times10^{-5}$.
We then apply GRPO to the SFT-initialized policy
at a learning rate of $10^{-6}$, sampling eight candidate
scripts per input and setting the KL penalty coefficient
to $0.04$. Further implementation details are provided in Appendix~\ref{sec:implementation}.

\Needspace{0.29\textheight}
\subsection{Online A/B Testing}
\input{tables/online_ab}

To assess whether \textsc{GameHook} improves viewing engagement and advertising effectiveness, we conducted a ten-day A/B test on a short-video platform. The experiment used device-level random assignment, with 10\% of traffic allocated to each of the experimental and control groups. \textsc{GameHook} ads were shown to the experimental group while the control group received a mix of existing game ads, mainly edited or reused video creatives. We measured Effective View Rate (EVR), Click-Through Rate (CTR), game DAU, and returning game devices.
As shown in Table~\ref{tab:online_ab}, \textsc{GameHook} achieves relative improvements of 6.740\% in EVR and 3.565\% in CTR compared with the control group. Game DAU and returning game devices also increase by 1.863\% and 5.760\%, respectively. These gains in advertising engagement and game participation are consistent with \textsc{GameHook’s} design: group-level preferences guide personalized hooks, while joint planning supports narrative continuity with authentic gameplay footage.

\input{tables/paradigms_online}
To put the A/B gains in context, we use online delivery logs to examine whether CTR and EVR move together across ad production paradigms. Relative to Video Editing, Non-personalized Generation shows a CTR increase of 2.211 percentage points (pp) but an EVR decrease of 9.993 pp (Table~\ref{tab:paradigms_online}). 
This divergence indicates that improved click response does not necessarily coincide with stronger viewing engagement. Motivated by this observation, we designed a joint reward that combines URM-predicted click and effective-view probabilities to guide GRPO optimization of \textsc{GameHook}'s planning policy. Subsequent online evaluation shows that \textsc{GameHook} improves both metrics, increasing CTR by 0.132 pp and EVR by 3.027 pp relative to Video Editing.

\subsection{Offline Evaluation}

\paragraph{Automatic evaluation.}
To examine whether \textsc{GameHook} improves personalization while preserving gameplay fidelity and narrative coherence, we compare it with Video Editing and Non-personalized Generation. GPT-6 Sol~\cite{openai_gpt6_sol} scores Personalization, Game Fidelity, and Narrative Coherence on a 0–10 scale, while VBench~\cite{huang2024vbench} evaluates Motion Smoothness.
Evaluation details are provided in Appendix~\ref{sec:supp-evaluation}.

\input{tables/paradigms_offline}

\Needspace{6\baselineskip}
As shown in Table~\ref{tab:paradigms_offline}, Video Editing achieves high gameplay fidelity but limited personalization, whereas Non-personalized Generation improves narrative coherence at the expense of gameplay fidelity. \textsc{GameHook} outperforms both baselines across all four dimensions, achieving scores of 8.10 in Personalization and 9.10 in Game Fidelity. These results demonstrate the effectiveness of our hybrid design, which combines personalized hook generation with authentic gameplay footage, while coordinating their transition to maintain narrative coherence. Gemini 4 Neon~\cite{google2026gemini4neon} ranked the three methods in the same order as GPT-6 Sol on all three model-scored dimensions (Appendix~\ref{sec:supp-cross-model}, Table~\ref{tab:supp-cross-model}).

\paragraph{Human evaluation.} Eight experts independently judged blinded ad pairs in randomized order, with ties allowed. \textsc{GameHook} won more than half of valid judgments against each baseline on personalization, game fidelity, and narrative coherence. Its game fidelity win rates were 61.9\% against Video Editing and 73.1\% against Non-personalized Generation (Table~\ref{tab:supp-human}). The human evaluation protocol appears in Appendix~\ref{sec:supp-human}.

\input{tables/supp_human_evaluation}

\Needspace{8\baselineskip}
\subsection{Qualitative Results}
Figure~\ref{fig:demo} illustrates how \textsc{GameHook} connects personalized hooks to authentic gameplay footage.
Across the five examples, the hooks draw on group-level preferences to capture viewers' attention through interest-aligned storytelling.
To turn that attention into interest in playing, each transition uses a visual cue from the story to lead into footage of a corresponding action that viewers can try for themselves in the game. In \emph{Makeup Princess}, a comedy sketch makes the reveal of rainbow eyeshadow its punchline. The cut to the game character's bare eyelid presents the look as something viewers can recreate. In
\emph{Lunch Box Ready}, a father and daughter express care by packing a meal before saying goodbye. The footage picks up the unfinished task with a similar overhead view, inviting viewers to finish packing the lunch box themselves. Appendix~\ref{sec:supp-ad-paradigms} compares the three production paradigms on a common scooter-delivery task. The comparisons in Appendix~\ref{sec:supp-gameplay-fidelity} show that even with the original gameplay video as a reference, generated footage can misrepresent how the game responds to player input or how objects are arranged on screen.

\input{figures/demo}

\Needspace{6\baselineskip}
\subsection{In-depth Analysis}
\label{sec:reward_validation}

\paragraph{Effects of reward model inputs.}
To examine whether user interests and ad content provide complementary information for response prediction, we compare three separately trained reward models on the held-out interaction test set. Ad-only RM uses ad content, comprising the structured ad script and associated game information; User-only RM uses only individual user interests; and our user-conditioned RM (URM) combines both input types. We evaluate click and effective-view prediction using AUC and LogLoss. User-only RM outperforms Ad-only RM, while URM further improves both prediction tasks, achieving CTR and EVR AUCs of 0.7728 and 0.6939, respectively, and the lowest LogLoss for both outcomes (Table~\ref{tab:reward_validation}). This pattern suggests that user interests capture response tendencies, while ad content provides additional information about responses to specific ads. By fusing user and ad representations, URM accounts for both individual interests and ad content, providing user-conditioned feedback for planning policy optimization before video generation.

\begingroup
\setlength{\intextsep}{5pt plus 1pt minus 1pt}
\captionsetup[table]{skip=4pt}
\captionsetup[figure]{skip=5pt}
\input{tables/reward_validation}

\Needspace{11\baselineskip}
\paragraph{Effects of policy optimization and reward objectives.}
To examine how policy optimization and reward objectives affect the balance between click response and viewing engagement, we compare SFT with three GRPO variants using click-only, effective-view-only, and joint rewards. All GRPO variants start from the same SFT checkpoint. We evaluate generated scripts with the frozen URM used for optimization and report relative improvements in predicted CTR and EVR over pretrained Qwen3-VL (Table~\ref{tab:planning_ablation}). SFT increases both predicted metrics, and all GRPO variants yield further gains. Click-only and effective-view-only rewards achieve the highest predicted CTR and EVR, respectively. The joint reward yields improvements of 31.82\% in predicted CTR and 24.69\% in predicted EVR, with higher predicted EVR than click-only optimization and higher predicted CTR than effective-view-only optimization. Both predicted probabilities contribute to the joint reward and the relative advantages used in GRPO, allowing both response dimensions to influence planning policy updates. Figure~\ref{fig:grpo_case} shows an example in which the hook ending aligns more closely with the gameplay footage after GRPO. Appendix~\ref{sec:examples} presents further examples.

\input{tables/ablation}
\input{figures/grpo_case}
\FloatBarrier
\endgroup

%% file: tables/online_ab.tex
\begin{table}[H]
    \centering
    \caption{\textbf{Online A/B testing results in a real-world industrial setting.} We report relative improvements of the treatment group over the control group, which received a mix of existing game ads. EVR, CTR, and DAU denote effective view rate, click-through rate, and daily active users, respectively. All improvements are statistically significant ($p < 0.01$).}
    \label{tab:online_ab}

    \reporttableformat
    \begin{tabular*}{0.56\linewidth}{@{\extracolsep{\fill}}lr@{}}
        \toprule
        \textbf{Metric} & \textbf{Relative Lift} \\
        \midrule
        EVR                    & +6.740\% \\
        CTR                    & +3.565\% \\
        Game DAU               & +1.863\% \\
        Returning Game Devices & +5.760\% \\
        \bottomrule
    \end{tabular*}
\end{table}

%% file: tables/paradigms_online.tex
\begin{table}[!htbp]
    \centering
    \caption{\textbf{Online comparison of three game video advertising paradigms.} We report changes in CTR and EVR, measured in percentage points (pp), relative to the rule-based video editing.}
    \label{tab:paradigms_online}

    \reporttableformat
    \begin{tabular*}{0.72\linewidth}{@{\extracolsep{\fill}}lrr@{}}
        \toprule
        \textbf{Method}
        & \textbf{$\Delta$CTR (pp)}$\uparrow$
        & \textbf{$\Delta$EVR (pp)}$\uparrow$ \\
        \midrule
        Non-personalized Generation
        & \textbf{+2.211} & $-9.993$ \\

        \addlinespace[2pt]
        \textbf{\textsc{GameHook}}
        & +0.132 & \textbf{+3.027} \\
        \bottomrule
    \end{tabular*}
\end{table}

%% file: tables/paradigms_offline.tex
\begin{table}[!htbp]
    \centering
    \caption{\textbf{Offline evaluation of three game video advertising paradigms,} including Personalization (Pers.), Game Fidelity (Fid.), Narrative Coherence (Coh.), and Motion Smoothness (MS).}
    \label{tab:paradigms_offline}

    \reporttableformat
    \begin{tabular*}{0.76\linewidth}{@{\extracolsep{\fill}}lrrrr@{}}
        \toprule
        \textbf{Method}
        & \textbf{Pers.}$\uparrow$
        & \textbf{Fid.}$\uparrow$
        & \textbf{Coh.}$\uparrow$
        & \textbf{MS}$\uparrow$ \\
        \midrule
        Video Editing
        & 3.20 & 8.70 & 6.50 & 0.878 \\

        Non-personalized Generation
        & 4.00 & 7.80 & 7.90 & 0.955 \\

        \addlinespace[2pt]
        \textbf{\textsc{GameHook}}
        & \textbf{8.10}
        & \textbf{9.10}
        & \textbf{8.40}
        & \textbf{0.963} \\
        \bottomrule
    \end{tabular*}
\end{table}

%% file: tables/supp_human_evaluation.tex
\smallskip\noindent\begin{minipage}{\linewidth}
\centering
\captionsetup{hypcap=false}
\captionof{table}{\textbf{Blinded pairwise comparisons of \textsc{GameHook} against the two baselines.} Win, tie, and loss denote the percentages of valid judgments in which raters prefer \textsc{GameHook}, rate the two ads equally, or prefer the baseline, respectively.}
\label{tab:supp-human}

\reporttableformat
\begin{tabular*}{0.89\linewidth}{@{\extracolsep{\fill}}llrrr@{}}
\toprule
\textbf{Dimension} & \textbf{Baseline} & \textbf{Win (\%)} & \textbf{Tie (\%)} & \textbf{Loss (\%)} \\
\midrule
Personalization & Video Editing & 89.2 & 7.5 & 3.3 \\
 & Non-personalized Generation & 85.8 & 9.2 & 5.0 \\
\addlinespace[2pt]
Game Fidelity & Video Editing & 61.9 & 25.4 & 12.7 \\
 & Non-personalized Generation & 73.1 & 16.8 & 10.1 \\
\addlinespace[2pt]
Narrative Coherence & Video Editing & 70.8 & 19.2 & 10.0 \\
 & Non-personalized Generation & 64.2 & 25.0 & 10.8 \\
\bottomrule
\end{tabular*}
\par
\end{minipage}

%% file: figures/demo.tex
\begin{figure}[H]
    \centering
    \includegraphics[width=\textwidth]{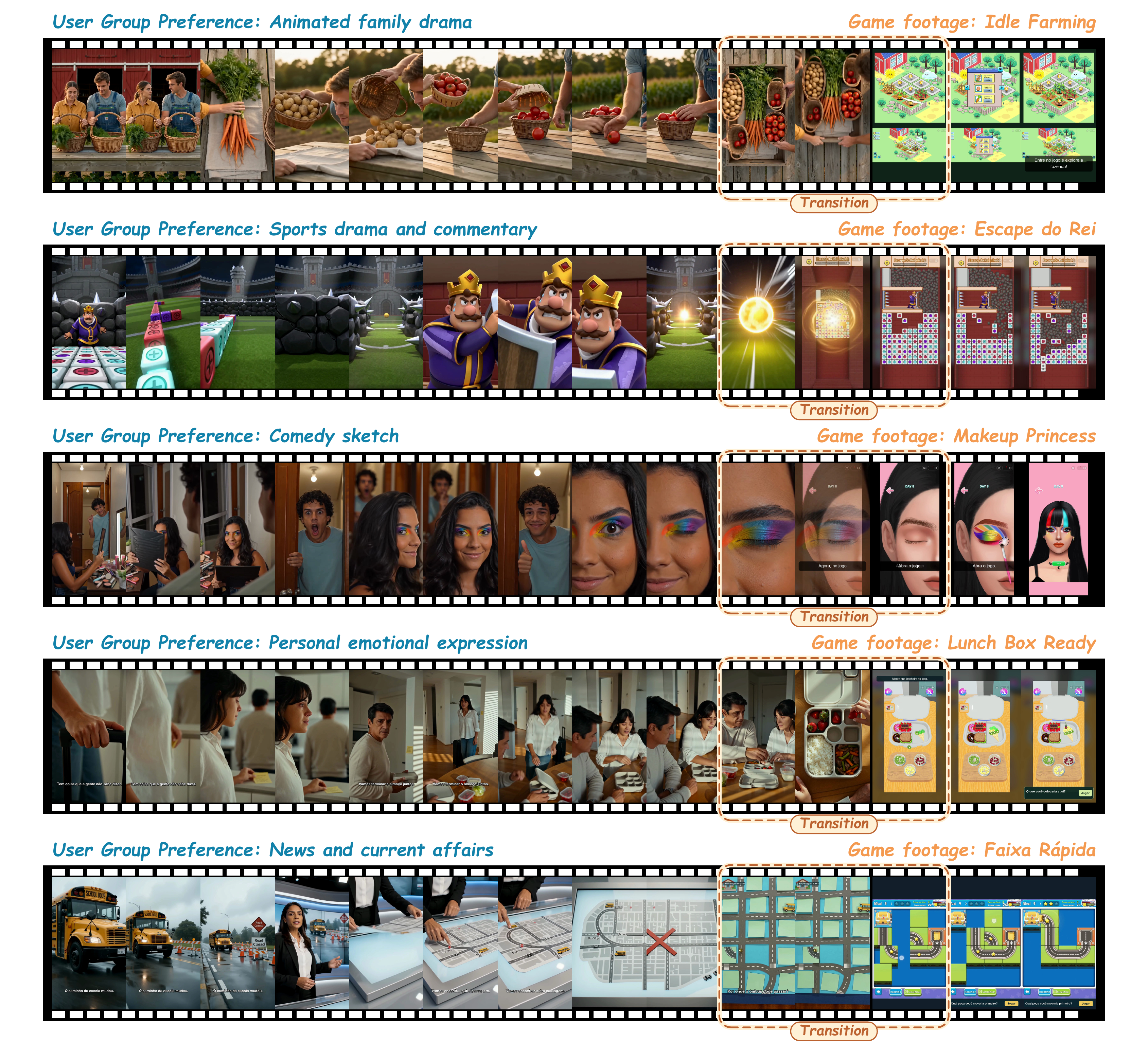}
    \caption{\textbf{Qualitative examples of personalized game ads generated by \textsc{GameHook}.} Each row shows a personalized hook seamlessly transitioning into authentic gameplay footage, with orange dashed boxes marking the transitions.}
    \label{fig:demo}
\end{figure}

%% file: tables/reward_validation.tex
\begin{table}[H]
    \centering
    \caption{\textbf{Effects of reward model inputs on the held-out test set.}}
    \label{tab:reward_validation}

    \reporttableformat
    \begin{tabular*}{0.81\linewidth}{@{\extracolsep{\fill}}lrrrr@{}}
        \toprule
        \multirow{2}{*}{\textbf{Variants}}
        & \multicolumn{2}{c}{\textbf{CTR}}
        & \multicolumn{2}{c}{\textbf{EVR}} \\
        \cmidrule(lr){2-3}\cmidrule(lr){4-5}
        & \textbf{AUC}$\uparrow$ & \textbf{LogLoss}$\downarrow$
        & \textbf{AUC}$\uparrow$ & \textbf{LogLoss}$\downarrow$ \\
        \midrule
        Ad-only RM
        & 0.6720 & 0.0970 & 0.6062 & 0.2058 \\
        User-only RM
        & 0.7495 & 0.0926 & 0.6836 & 0.1990 \\
        \textbf{User-conditioned RM (Ours)}
        & \textbf{0.7728} & \textbf{0.0892}
        & \textbf{0.6939} & \textbf{0.1968} \\
        \bottomrule
    \end{tabular*}
\end{table}

%% file: tables/ablation.tex
\begin{table}[!htbp]
    \centering

    \caption{\textbf{Effects of policy optimization and reward objectives.} We report relative improvements in CTR and EVR over the pretrained Qwen3-VL~\cite{qwen3_vl}, as estimated by our trained URM.}
    \label{tab:planning_ablation}
    \reporttableformat
    \begin{tabular*}{0.74\linewidth}{@{\extracolsep{\fill}}lrr@{}}
        \toprule
        \textbf{Variants}
        & \textbf{Pred. CTR uplift} $\uparrow$
        & \textbf{Pred. EVR uplift} $\uparrow$ \\
        \midrule
        SFT
        & +12.88\%
        & +10.46\% \\
        SFT + GRPO, click-only
        & \textbf{+35.61\%}
        & +14.64\% \\
        SFT + GRPO, effective-view-only
        & +18.94\%
        & \textbf{+26.15\%} \\
        \textbf{\textsc{GameHook} (SFT + GRPO)}
        & +31.82\%
        & +24.69\% \\
        \bottomrule
    \end{tabular*}
\end{table}

%% file: figures/grpo_case.tex
\enlargethispage{5pt}
\begin{figure}[H]
    \vspace*{5pt}
    \centering
    \captionsetup{width=0.85\linewidth,justification=raggedright,singlelinecheck=false}
    \includegraphics[width=0.65\linewidth]{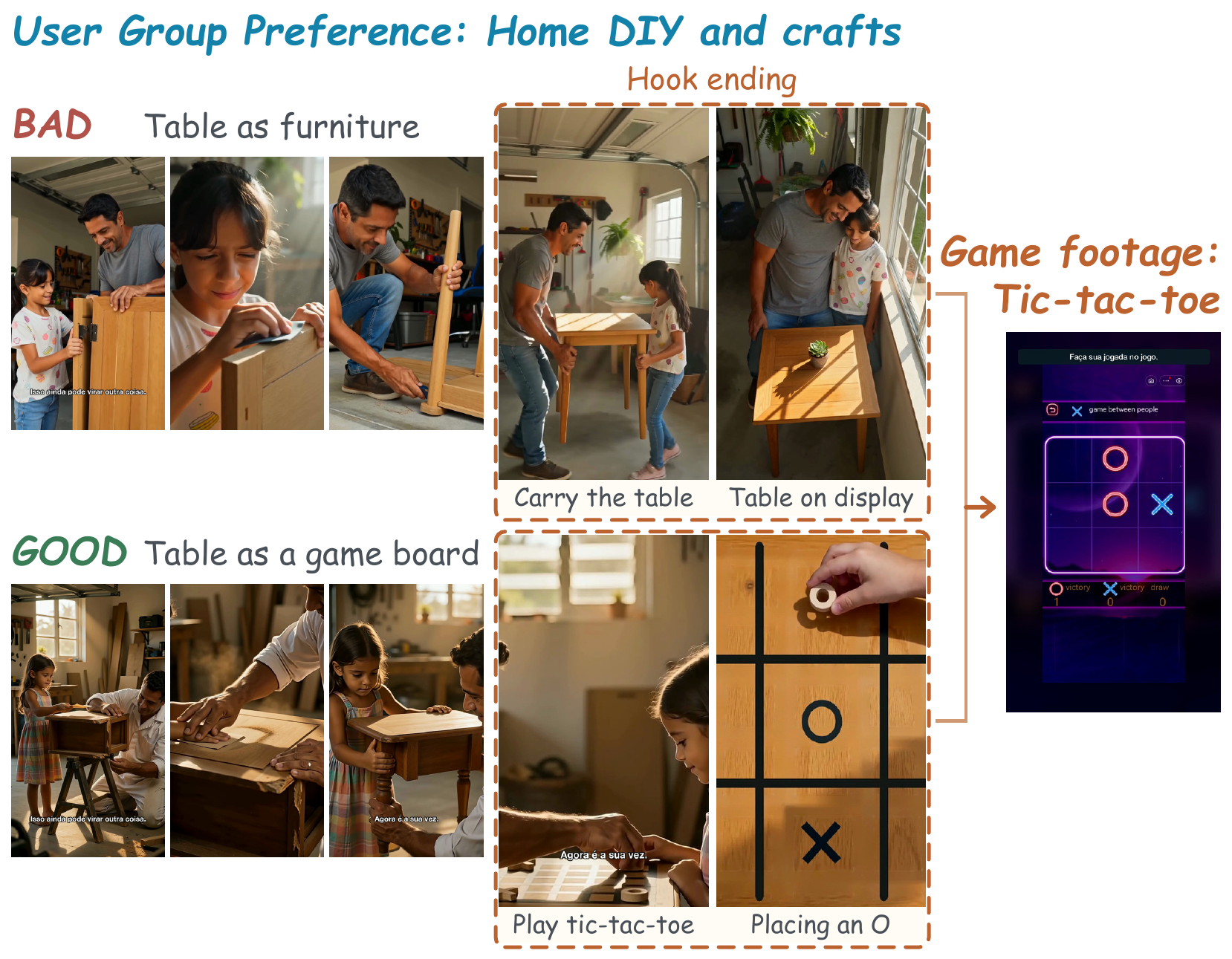}
    \caption{\textbf{Qualitative comparison before and after GRPO optimization.} GRPO improves the semantic alignment between personalized hooks and authentic gameplay, enabling more coherent and natural transitions. Orange dashed boxes highlight the hook endings before (top) and after (bottom) GRPO.}
    \label{fig:grpo_case}
\end{figure}

%% file: sec/5_conclusion.tex
\section{Conclusion}
\label{sec:conclusion}

We presented \textsc{GameHook}, a hook-centric multi-agent framework that combined personalized generative hooks with authentic gameplay footage. Through feedback-driven ad planning, it achieved significant improvements in viewing engagement and advertising effectiveness, as validated by real-world A/B testing at industrial scale. More broadly, our findings highlighted a promising direction for engaging and trustworthy generative advertising, where personalization could transform ads into content worth watching in its own right without compromising faithful product representation. Rather than exaggerating or fabricating product features to attract attention, generative advertising could create value by presenting authentic products in more compelling and personalized ways.

%% file: sec/X_suppl.tex
\clearpage
\appendix
\raggedbottom

\reportappendixheading
  {\normalsize\setlength{\parindent}{0pt}\setlength{\parskip}{5pt}
   We describe the data and training settings for the user-conditioned reward model, along with the validity checks applied to candidate scripts during GRPO training (Section~\ref{sec:supp-training}). To evaluate the resulting ads, we conduct blinded human comparisons (Section~\ref{sec:supp-human}) and compare scores from Gemini 4 Neon and GPT-6 Sol (Section~\ref{sec:supp-cross-model}). The qualitative examples show how the three game advertising paradigms differ in practice. We compare gameplay generated with different reference inputs against the authentic footage used by \textsc{GameHook}, and use paired examples to illustrate how a personalized hook can set up the player's first in-game action (Section~\ref{sec:comparisons}).

   We provide the prompts for all three agents and the settings used to generate and compose the videos (Section~\ref{sec:implementation}). The protocol for Table~\ref{tab:paradigms_offline} gives the evaluation prompts and explains how VBench measures motion smoothness (Section~\ref{sec:supp-evaluation}).
   \par}

\section{Training and Inference Details}
\label{sec:supp-training}
\subsection{Reward Model Data and Training}
\label{sec:supp-urm-training}
\paragraph{Data split.} We partition the dataset based on group profile–target game pairs rather than individual interaction records. Since each pair corresponds to multiple user interactions, the proportions of interaction records may differ from the reported split ratios. As users may belong to multiple groups and interact with different game ads, the same user may appear across different splits.

\paragraph{Feedback labels and training settings.} The URM jointly predicts CTR and EVR using real-world user interaction records. We apply task-specific masks to ensure that each loss is computed only on interactions with valid feedback labels. Specifically, click prediction requires a verified game-card impression, while effective-view prediction requires a verified video impression or play event. The training settings are summarized in Table~\ref{tab:supp-urm-settings}.

\input{tables/supp_urm_settings}

\subsection{Script Validity Checks for GRPO}
\label{sec:supp-grpo-validity}
During GRPO~\cite{deepseekmath} training, the validity indicator $H(y)$ in Eq.~(\ref{eq:policy_reward}) applies three requirements to each candidate script $y$. \textbf{\textit{Component completeness}} requires the script to specify the personalized hook, the selected gameplay clip and its in-point, and the transition from the hook to gameplay. \textbf{\textit{Timestamp consistency}} requires the gameplay start time on the ad timeline to match the combined duration of the retained hook and transition. \textbf{\textit{Gameplay relevance}} requires the player actions and game responses described in the script to match those shown in the selected clip.

\clearpage
\section{Human Evaluation}
\label{sec:supp-human}
We use blinded pairwise comparisons to evaluate \textsc{GameHook} against the two baselines in Table~\ref{tab:paradigms_offline} across three dimensions: personalization, game fidelity, and narrative coherence. For each game and target group preference, we pair the \textsc{GameHook} ad separately with the \emph{Video Editing} ad and the \emph{Non-personalized Generation} ad. We recruited eight experts with experience evaluating game ad creatives. We hide method names and randomize the presentation order within each pair. Raters read the target group preference description, watch both ads in full, and answer the following questions independently.
\begin{itemize}[leftmargin=15pt,topsep=3pt,itemsep=2pt,parsep=0pt]
\item \textbf{Personalization.} Which ad better reflects the target group's stated preferences?
\item \textbf{Game Fidelity.} Compared with the authentic gameplay footage, which ad more accurately depicts what players see, the actions they can take, and how the game responds?
\item \textbf{Narrative Coherence.} In which ad do the events and actions connect more naturally from the opening into gameplay, making the story easier to follow?
\end{itemize}
For each question, raters may select either ad or a tie. For each baseline and criterion, we report win, tie, and loss rates after excluding judgments for which the available evidence was insufficient.
Table~\ref{tab:supp-human} reports the win, tie, and loss rates for each baseline and criterion.

\section{Cross-Model Consistency in Offline Evaluation}
\label{sec:supp-cross-model}
We use Gemini 4 Neon~\cite{google2026gemini4neon} to evaluate ads produced under the three advertising paradigms and compare its rankings with those obtained from the GPT-6 Sol~\cite{openai_gpt6_sol} scores in Table~\ref{tab:paradigms_offline}. We use the shared system prompt and the three dimension-specific evaluation prompts in Sec.~\ref{sec:supp-eval-prompts}. For each ad, Gemini 4 Neon scores Personalization, Game Fidelity, and Narrative Coherence separately on a 0--10 scale. Each request hides the method name and includes the materials required for that dimension. The Personalization prompt includes the target group preference description, and the Game Fidelity prompt includes the authentic gameplay footage as a reference.
Table~\ref{tab:supp-cross-model} and Table~\ref{tab:paradigms_offline} rank the methods in the same order on all three dimensions, with \textsc{GameHook}'s largest margins over both baselines on personalization.

\input{tables/supp_cross_model}

\Needspace{8\baselineskip}
\section{Qualitative Comparisons}
\label{sec:comparisons}

\subsection{Three Advertising Paradigms}
\label{sec:supp-ad-paradigms}

Figure~\ref{fig:supp-advertising-paradigms} illustrates the three methods compared in Table~\ref{tab:paradigms_offline} using \emph{Entrega Alucinante}, a scooter delivery game. The target group is interested in food preparation. Video Editing opens directly on recorded delivery gameplay, preserving the gameplay but leaving the group's preference unaddressed. Non-personalized Generation depicts a similar street and rider but adds a curbside skid absent from the recording. \textsc{GameHook} opens with a cook preparing a meal and cuts to authentic delivery footage as the rider picks up the order. The meal the viewer has just seen prepared is now the order to be delivered.

\Needspace{5\baselineskip}
This comparison motivates the design of \textsc{GameHook} as a hook-centric multi-agent framework. By jointly planning the personalized hook and its transition to authentic gameplay footage, \textsc{GameHook} introduces the game through a story that reflects the audience's interests. The in-game delivery task then continues that story while preserving gameplay fidelity.

\input{figures/supp_paradigms}
\Needspace{6\baselineskip}

\subsection{Gameplay Fidelity}
\label{sec:supp-gameplay-fidelity}

Figures~\ref{fig:supp-brain-wash-gameplay} and~\ref{fig:supp-lunch-box-ready-gameplay} compare generated gameplay with authentic recordings for \emph{Brain Wash} and \emph{Lunch Box Ready}, respectively. We use these cases to test whether visual references improve gameplay fidelity when generating a complete personalized ad. For each game and target group, the Planning Agent writes an ad script based on the group's preference profile and game information. The generator uses the same script in all three conditions and receives no visual reference, three reference frames, or a reference video. Both types of reference come from the same gameplay recording used by \textsc{GameHook}. We generate a complete ad in each condition and show only its gameplay segment alongside the authentic footage. Blue outlines identify the three frames supplied in the reference-frame condition.

\input{figures/supp_gameplay_fidelity}

The two examples show distinct ways direct gameplay generation can depart from the source footage. It can alter how the game responds to player input or how objects are arranged and change on screen. To preserve both aspects of gameplay fidelity, \textsc{GameHook} uses authentic footage for the gameplay segment. The final hook action, transition timing, and continuity in the narration connect the personalized story to that footage. What draws viewers into the story thus leads to an experience the game can deliver. More broadly, authentic product experiences can provide the basis for creative stories that appeal to different audiences while giving each an accurate sense of the product.

\input{figures/supp_hook_transitions}
\subsection{Hook-to-Gameplay Transitions Before and After GRPO}
\label{sec:examples}
\textsc{GameHook} uses GRPO to optimize the Planning Agent's script generation policy with a joint reward that combines predicted effective-view and click probabilities. Effective viewing reflects the ad's ability to sustain attention, while clicking reflects the viewer's interest in exploring the game. Optimizing both objectives encourages the Planning Agent to design hooks that attract viewers and carry their interest into gameplay. In the more coherent transitions, the personalized hook sets up the first player action before the cut to gameplay. This connects the viewer's interest in the story to a specific action they can perform in the game.

Figure~\ref{fig:grpo_case} compares transitions before and after GRPO. Figures~\ref{fig:supp-hook-pairs-1}--\ref{fig:supp-hook-pairs-4} show eight pairs matched by game and group preference, with more coherent transitions below.

\newgeometry{left=.82in,right=.82in,top=.47in,bottom=.72in,footskip=23pt}
\vspace*{12pt}
\supptransitionOne

\vspace{12pt}

\supptransitionTwo

\newpage

In Figure~\ref{fig:supp-hook-pairs-3}, both hooks for \emph{Brain Wash} reflect the group's preference for supernatural horror. The upper row cuts directly from the character's reaction in the dark to the phone-unlocking puzzle. The lower row shows the character reaching for a key on the phone before the cut, so entering the passcode in the game continues an action already underway.

\supptransitionThree

\vspace{8pt}

\supptransitionFour
\restoregeometry

\input{sec/supp_implementation}

\section{Offline Evaluation Protocol}
\label{sec:supp-evaluation}
\subsection{Evaluation Prompts}
\label{sec:supp-eval-prompts}
For the three model-scored dimensions in Table~\ref{tab:paradigms_offline}, we pair the shared system prompt with a dimension-specific prompt and score each dimension independently.

\begin{gamehookprompt}{Shared System Prompt}
You are evaluating a game video ad. Evaluate only the criterion specified in the dimension-specific prompt. Base your judgment on the materials provided for that criterion. Follow its scoring rubric and output format, and support your judgment with a specific observation.
\end{gamehookprompt}

\begin{gamehookprompt}{Personalization}
\promptfield{Input} A game ad and the target group preference profile.
\promptfield{Task} Score how specifically the ad reflects the target group's preferences. Identify a preference in the profile and examine how it is expressed in the ad. Consider the choice of gameplay, the activity shown, the characters' goals, or the way the story unfolds. An ad can express a preference through gameplay alone.
\promptfield{Scoring} Assign one integer from 0 to 10 using the following ranges.
\begin{itemize}[leftmargin=13pt,labelsep=4pt,topsep=2pt,itemsep=2pt,parsep=0pt,partopsep=0pt]
\item \textbf{0--2:} The ad has little identifiable connection to the profile. At most, a background detail or passing mention loosely matches a stated interest.
\item \textbf{3--5:} A recognizable theme matches the profile, but the activity or story remains generic. The same content would fit a broad audience equally well.
\item \textbf{6--8:} A specific preference shapes a meaningful choice in the ad, such as the gameplay featured or the action a character takes. Score higher within this range when that choice is central to the ad.
\item \textbf{9--10:} A specific preference shapes both what the ad features and how it develops. The connection is evident across the central activity or narrative.
\end{itemize}
\promptfield{Output} Return the score and a brief justification naming the relevant preference and the moment in the ad that best supports your judgment.
\end{gamehookprompt}

\begin{gamehookprompt}{Game Fidelity}
\promptfield{Input} A game ad and reference gameplay footage from the same game.
\promptfield{Task} Score how faithfully the ad represents the playable experience. First identify the main action the ad suggests a player can perform and the outcome it suggests will follow. Compare these with the controls, actions, and state changes visible in the reference. Include a fictional scene in the assessment only if it implies a playable feature or outcome.
\promptfield{Scoring} Assign one integer from 0 to 10 according to how a discrepancy would affect a viewer's expectation of play.
\begin{itemize}[leftmargin=13pt,labelsep=4pt,topsep=2pt,itemsep=2pt,parsep=0pt,partopsep=0pt]
\item \textbf{0--2:} The reference contradicts the central advertised mechanic or outcome. A viewer would expect a substantially different game interaction.
\item \textbf{3--5:} The broad activity is recognizable, but an important control, required action, or result differs from the reference.
\item \textbf{6--8:} The main action and outcome are faithful. A discrepancy remains in an intermediate step, a feedback cue, or a visible game state. Score lower within this range when the discrepancy changes how the action would be understood.
\item \textbf{9--10:} The advertised actions, their order, and the resulting feedback are supported by the reference. Any visible differences are incidental to the playable experience.
\end{itemize}
A feature missing from a short reference clip is unverified. If the clip gives too little evidence to judge the central gameplay claim, return \emph{insufficient evidence} in place of a numeric score.
\promptfield{Output} Return the score and a brief comparison of the most informative moment in the ad with the corresponding moment in the reference. If evidence is insufficient, specify which action or outcome could not be assessed.
\end{gamehookprompt}

\begin{gamehookprompt}{Narrative Coherence}
\promptfield{Input} A game ad presented in chronological order.
\promptfield{Task} Score how easily a viewer can follow the progression of events within the ad. Identify what is happening before and after its most important transition. For an ad with a hook, examine how the hook ending prepares the viewer for the first gameplay action. For an ad that opens directly with gameplay, examine how the game state, player action, and resulting feedback lead into one another. Either structure can receive any score from 0 to 10.
\promptfield{Scoring} Assign one integer from 0 to 10 using the following ranges.
\begin{itemize}[leftmargin=13pt,labelsep=4pt,topsep=2pt,itemsep=2pt,parsep=0pt,partopsep=0pt]
\item \textbf{0--2:} Individual shots may be recognizable, but their sequence has little discernible logic. The viewer cannot tell how the main events relate.
\item \textbf{3--5:} The broad sequence is understandable, but a key change in goal, action, or game state lacks setup. The viewer must supply a substantial missing connection.
\item \textbf{6--8:} The main progression is clear. A transition may be abrupt or briefly ambiguous, but the surrounding action makes the connection understandable.
\item \textbf{9--10:} Each consequential change follows clearly from what came before. A goal, action, or game state established in one scene makes the next event easy to understand.
\end{itemize}
\promptfield{Output} Return the score and a brief justification describing the events on either side of the transition that most influenced your judgment. Explain what connects them or what connection is missing.
\end{gamehookprompt}

\subsection{Motion Smoothness}
VBench~\cite{huang2024vbench} retains every other frame of the input sequence and predicts each intermediate frame from the two surrounding frames. It compares each prediction with the corresponding original frame and averages the absolute pixel differences. A smaller average difference yields a higher Motion Smoothness score.

%% file: tables/supp_urm_settings.tex
\begin{table}[!ht]
\centering
\caption{\textbf{Model and training settings for the user-conditioned reward model.}}
\label{tab:supp-urm-settings}

\reporttableformat
\begin{tabular*}{0.75\linewidth}{@{\extracolsep{\fill}}lr@{}}
\toprule
\textbf{Parameter} & \textbf{Value} \\
\midrule
Frozen encoder output dimension & 1,024 \\
Projection output dimension & 128 \\
\addlinespace[2pt]
Optimizer & AdamW \\
Batch size & 2,048 \\
Learning rate for projections, attention, and shared MLP & $1\times10^{-5}$ \\
Learning rate for click and effective-view heads & $3\times10^{-5}$ \\
Dropout probability & 0.1 \\
Weight decay & 0.01 \\
Effective-view loss coefficient $\lambda$ (Eq.~(\ref{eq:reward_model_loss})) & 0.3 \\
\bottomrule
\end{tabular*}
\end{table}

%% file: tables/supp_cross_model.tex
\medskip\noindent\begin{minipage}{\linewidth}
\centering
\captionsetup{hypcap=false}
\captionof{table}{\textbf{Gemini 4 Neon scores for the three advertising methods.} Each entry is the mean score across ads for the corresponding method and dimension.}
\label{tab:supp-cross-model}

\reporttableformat
\begin{tabular*}{0.72\linewidth}{@{\extracolsep{\fill}}lrrr@{}}
\toprule
\textbf{Method} & \textbf{Pers.}$\uparrow$ & \textbf{Fid.}$\uparrow$ & \textbf{Coh.}$\uparrow$ \\
\midrule
Video Editing & 3.70 & 8.55 & 6.80 \\
Non-personalized Generation & 4.40 & 7.85 & 7.85 \\
\textsc{GameHook} & \textbf{7.95} & \textbf{8.80} & \textbf{8.20} \\
\bottomrule
\end{tabular*}
\par\medskip
\end{minipage}

%% file: figures/supp_paradigms.tex
\begin{figure}[H]
  \centering
  \includegraphics[width=.96\linewidth]{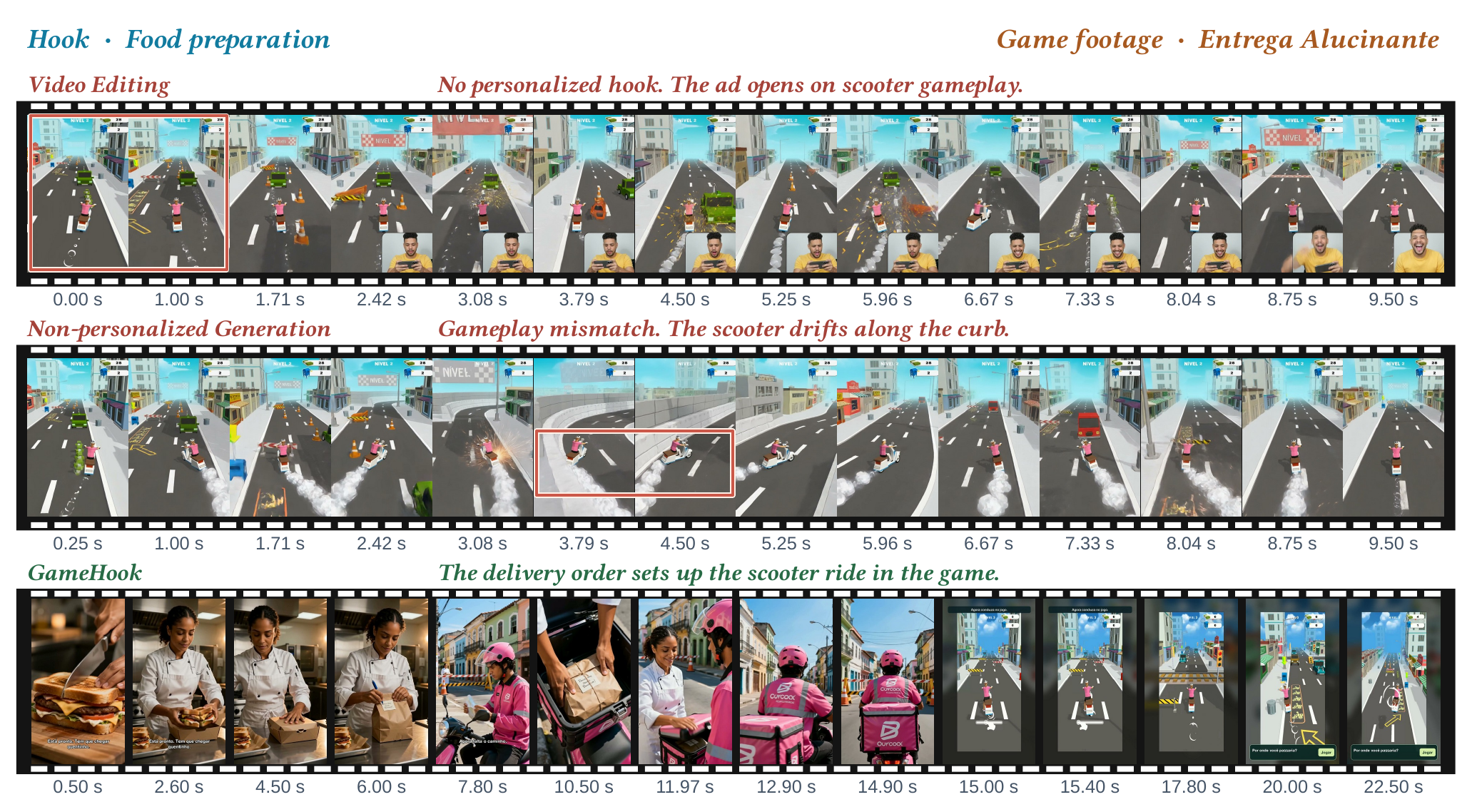}
  \caption{\textbf{Three advertising paradigms for \emph{Entrega Alucinante}.} The boxes mark the gameplay opening in Video Editing and the curbside skid in Non-personalized Generation.}
  \label{fig:supp-advertising-paradigms}
\end{figure}

%% file: figures/supp_gameplay_fidelity.tex
Figure~\ref{fig:supp-brain-wash-gameplay} shows \emph{Brain Wash} for a group interested in animated family drama. A family's wish to call a relative during a birthday gathering sets up the phone-unlocking puzzle. In the footage used by \textsc{GameHook}, entering \texttt{1234} triggers a red cross indicating rejection, after which all four input slots are cleared. The video-conditioned result reproduces the red cross, skips the entry and reset sequence, and adds \texttt{0} and \texttt{\#} to the keypad. It depicts a similar error cue while misrepresenting the player action and the resulting game response.

Figure~\ref{fig:supp-lunch-box-ready-gameplay} shows \emph{Lunch Box Ready} for a group interested in personal emotional expression. A father and his departing daughter prepare a farewell lunch, setting up the lunch-box packing task. In the footage used by \textsc{GameHook}, fruit is placed in the right compartment one color at a time, with ingredients still visible in the three bowls below. The video-conditioned result piles the colors together while all three bowls remain empty, changing the positions and states of the ingredients during packing.

\begingroup
\newcommand{\fidelityfigure}[3]{%
  \begin{minipage}[t]{.44\linewidth}
    \centering
    \captionsetup{type=figure,font=footnotesize,skip=4pt}
    \includegraphics[width=\linewidth]{#1}\par
    \caption{#2}\label{#3}
  \end{minipage}%
}
\par\addvspace{\medskipamount}
\noindent\makebox[\linewidth][c]{%
\fidelityfigure
  {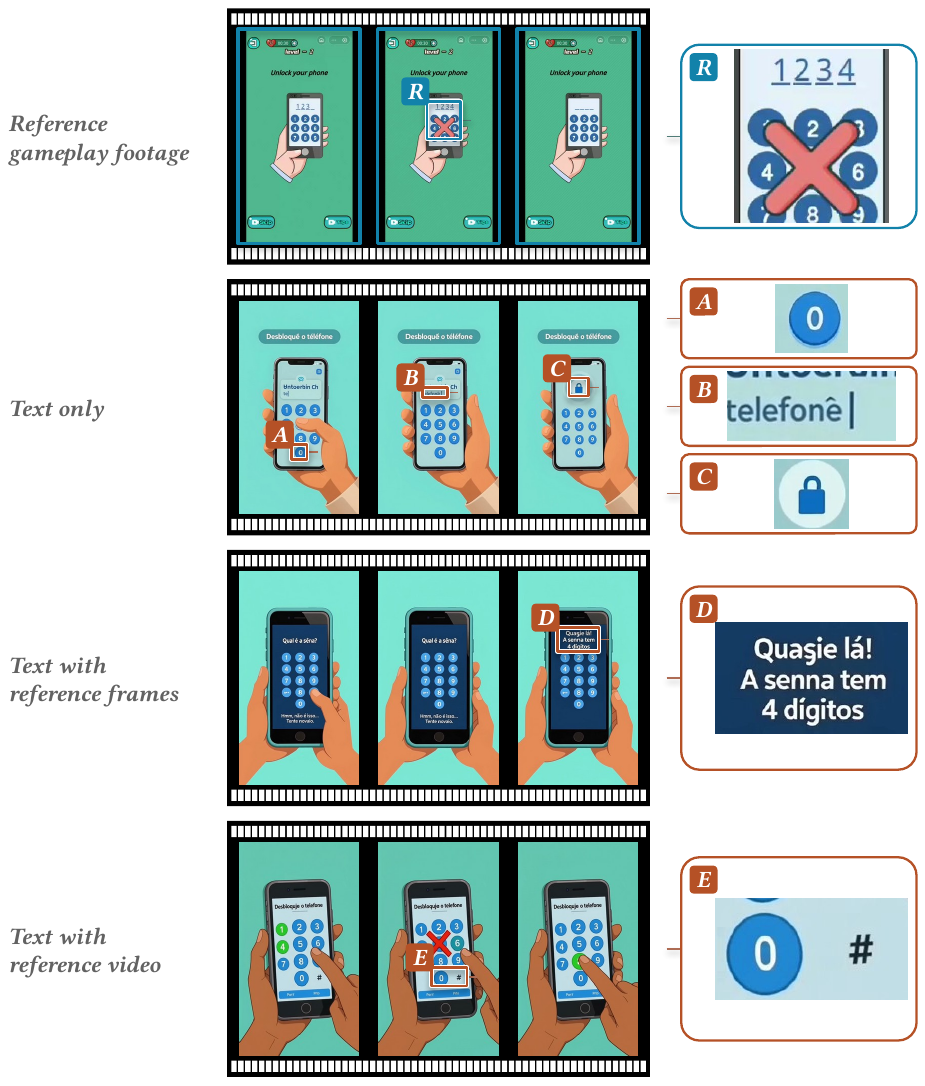}
  {\textbf{Gameplay fidelity in \emph{Brain Wash}.} Insets show the recording (R), text-only generation (A--C), and generation with reference frames (D) or a reference video (E). Blue outlines mark the three frames used for D.}
  {fig:supp-brain-wash-gameplay}%
  \hspace{.04\linewidth}%
\fidelityfigure
  {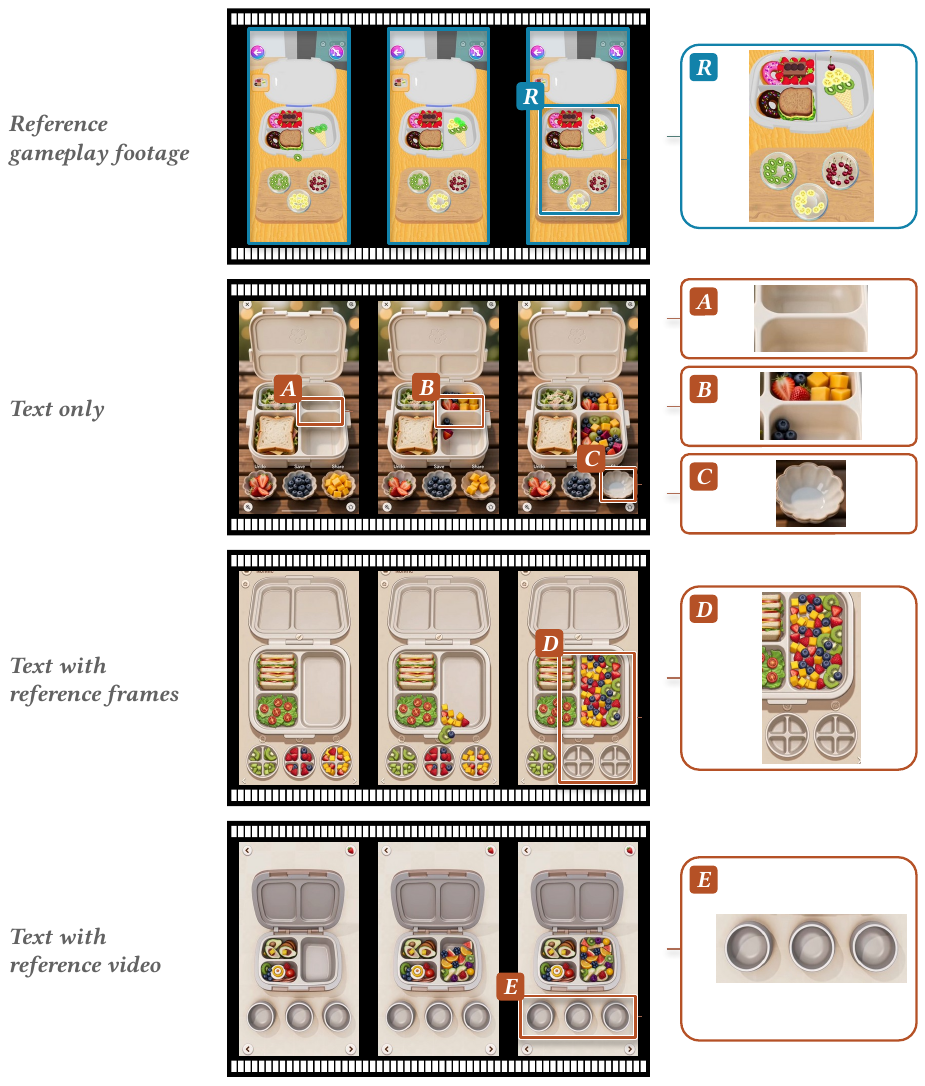}
  {\textbf{Gameplay fidelity in \emph{Lunch Box Ready}.} Insets show the recording (R), text-only generation (A--C), and generation with reference frames (D) or a reference video (E). Blue outlines mark the three frames used for D.}
  {fig:supp-lunch-box-ready-gameplay}%
}\par
\endgroup

%% file: figures/supp_hook_transitions.tex
\newlength{\supptransitionimagewidth}
\newcommand{\supptransitionfigure}[4][.80\linewidth]{%
  \par\noindent\makebox[\linewidth][c]{%
    \setlength{\supptransitionimagewidth}{.80\linewidth}%
    \begin{minipage}{#1}
      \centering
      \captionsetup{type=figure,skip=4pt}
      \foreach \casepage in {#2}{%
        \includegraphics[page=\casepage,trim=0 18bp 0 18bp,clip,width=\supptransitionimagewidth]{figures/assets/supp_hook_transitions.pdf}\par%
      }
      \caption{#3}\label{#4}%
    \end{minipage}%
  }\par
}
\newcommand{\supptransitionOne}{\supptransitionfigure{1,2}{\textbf{Paired transitions} for home DIY in \mbox{\emph{TicTacToe Pro}} and food preparation in \mbox{\emph{Entrega Alucinante}}. The orange dashed boxes labeled “Transition” mark where each hook ends and gameplay begins. In the delivery example, the upper row cuts from a dessert bowl to the rider. The lower row follows the departing rider from behind, matching the opening gameplay shot.}{fig:supp-hook-pairs-1}}
\newcommand{\supptransitionTwo}{\supptransitionfigure{3,4}{\textbf{Paired transitions} for animated family drama in \mbox{\emph{Brain Wash}} and an extreme survival challenge in \mbox{\emph{Carregador Deslizante}}.}{fig:supp-hook-pairs-2}}
\newcommand{\supptransitionThree}{\supptransitionfigure{5,6}{\textbf{Paired transitions} for a personal lifestyle vlog in \mbox{\emph{Mistura de Frutas}} and supernatural horror in \mbox{\emph{Brain Wash}}.}{fig:supp-hook-pairs-3}}
\newcommand{\supptransitionFour}{\supptransitionfigure{7,8}{\textbf{Paired transitions} for Brazilian sports commentary in \mbox{\emph{Pool Club}} and a Brazilian comedy sketch in \mbox{\emph{Mestre Estacionar}}.}{fig:supp-hook-pairs-4}}

%% file: sec/supp_implementation.tex
\newsavebox{\gamehookpromptcontent}
\newenvironment{gamehookprompt}[1]{%
  \par\addvspace{11pt}\noindent
  \begin{minipage}{\linewidth}%
    {\sffamily\fontsize{10.5}{12}\selectfont\bfseries\color{reportink} #1}\par\vspace{4pt}%
    \begin{lrbox}{\gamehookpromptcontent}%
      \begin{minipage}{\dimexpr\linewidth-20.5pt\relax}%
        \fontsize{10}{11.8}\selectfont\raggedright\setlength{\parindent}{0pt}%
}{%
      \end{minipage}%
    \end{lrbox}%
    \noindent\tikz[baseline=(body.base)]\node[
      inner xsep=10pt,inner ysep=6.4pt,outer sep=0pt,line width=.45pt,
      rounded corners=.8mm,draw=reportline,fill=reportpanel
    ] (body) {\usebox{\gamehookpromptcontent}};%
  \end{minipage}\par\addvspace{10pt}%
}
\newcommand{\promptfield}[1]{\par\addvspace{3pt}\noindent\textbf{#1.}\enspace}
\newenvironment{promptguidelines}{%
  \begin{enumerate}[leftmargin=13pt,labelsep=4pt,topsep=2pt,itemsep=2pt,parsep=0pt,partopsep=0pt]%
}{\end{enumerate}}

\begingroup
\raggedbottom
\section{Implementation Details of \textsc{GameHook}}
\label{sec:implementation}

The structured ad script specifies how the personalized hook leads into authentic gameplay footage and provides a shared reference for the three agents. We expand on the implementation in Section~\ref{sec:exp_details} with details on how planning inputs are constructed, the prompts used for script planning and hook generation, and the timing settings for composition.

\subsection*{Group-level Preference Modeling and Gameplay Grounding}
Clustering yields $N=24$ preference groups. For each group, we summarize the associated interest descriptions into a group preference profile. Gameplay footage annotation produces a library of clips with semantic descriptions. The Planning Agent receives both along with the target game information.

\begin{gamehookprompt}{Group Preference Summarization}
\promptfield{Input} Interest topics and corresponding preference descriptions from members of one preference group.
\promptfield{Task} Summarize the descriptions into a group preference profile for personalized ad planning.
\promptfield{Guidelines}
\begin{promptguidelines}
  \item \textbf{Identify shared preferences.} Consolidate semantically similar descriptions. Distinguish the group's shared interest topic from recurring preferences within that topic.
  \item \textbf{Describe preferences that can guide planning.} Identify recurring preferences for narrative situations, character motivations, conflicts, actions, or presentation styles. Express each preference with enough specificity to inform a creative decision.
  \item \textbf{Account for differences within the group.} Base each group-level observation on multiple input descriptions. Where descriptions differ, retain the supported common ground and indicate which preferences apply only to part of the group.
\end{promptguidelines}
\promptfield{Output} Return a concise group preference profile describing the group's main interests and specific preferences relevant to ad storytelling.
\end{gamehookprompt}

\begin{gamehookprompt}{Gameplay Footage Annotation}
\promptfield{Input} Developer-provided recordings of the target game.
\promptfield{Task} Identify segments containing salient gameplay events and write semantic descriptions for clip retrieval and transition planning.
\promptfield{Guidelines}
\begin{promptguidelines}
  \item \textbf{Choose segment boundaries.} Mark the start and end times in the source recording. Retain the continuous footage needed to relate the initial game state, the player action, and the game's response.
  \item \textbf{Describe gameplay in temporal order.} Record the state before the action, the visible player action and objects involved, and the resulting state change or feedback.
  \item \textbf{Describe visible states and the limits of the evidence.} Describe the opening and ending states to support the choice of a gameplay in-point. If the recording shows only an outcome, describe the visible state change and mark the triggering action as unconfirmed.
\end{promptguidelines}
\promptfield{Output} For each segment, return its source, start and end times, and a semantic description covering the key actions, game responses, and visible states at the segment boundaries.
\end{gamehookprompt}

\newpage
\subsection{Planning Agent}
The Planning Agent uses Qwen3-VL-8B~\cite{qwen3_vl} as its trainable backbone and generates the structured ad script using the prompt below.

\begin{gamehookprompt}{Script Planning}
\promptfield{Input} A group preference profile, target game information, and candidate clips with semantic descriptions from the gameplay footage library.
\promptfield{Task} Select a clip of authentic gameplay footage and write a structured ad script that plans the personalized hook, gameplay presentation, and the transition between them.
\promptfield{Planning guidelines}
\begin{promptguidelines}
  \item \textbf{Select the gameplay footage.} Use the visible player actions and game responses to select a clip that can follow the planned hook ending. Ground gameplay claims in observable evidence from the selected footage.
  \item \textbf{Design the personalized hook.} Use the group preference to shape the protagonist's goal, conflict, and actions. For each shot, specify its start and end times, subject, setting, framing, camera movement, key action, and final visual state.
  \item \textbf{Plan the transition.} Identify the visual cue in the final hook shot and the object, action, or game state at the start of the selected footage that carries it forward. Describe how the two segments connect and specify the gameplay in-point.
  \item \textbf{Plan the timing and audiovisual elements.} Specify the timing of the hook, transition, and gameplay segments, along with voiceover, audiovisual directions, and Call-to-Action (CTA) copy.
\end{promptguidelines}
\promptfield{Output} Return a structured ad script with the selected footage and its in-point, timestamped shot descriptions, the transition design, voiceover, audiovisual directions, and CTA.
\end{gamehookprompt}

\subsection{Hook Agent}
The Hook Agent uses Seedance~2.0~\cite{seedance2} to generate candidate hooks from the shot plan and GPT-5.6 Sol~\cite{openai_gpt56_sol} to inspect eight sampled frames in temporal order. Verification identifies unmet script requirements and the affected shots. The Hook Agent uses these findings to revise the instructions for the next generation attempt while preserving the scripted narrative and transition requirements. It passes the resulting hook to the Composition Agent.

\medskip
Batch generation uses 9:16 portrait video at 720p with native audio enabled. We assign integer seeds by candidate index and record the seed used for each generation request. The request includes a prompt compiled from the shot descriptions and a negative prompt, with optional first-frame conditioning.

\begin{gamehookprompt}{Video Generation}
\promptfield{Input} Shot descriptions, voiceover, audiovisual directions, and the transition design from the structured ad script.
\promptfield{Task} Generate the personalized hook in the specified shot order and depict the scripted transition cue in the final shot.
\promptfield{Generation guidelines}
\begin{promptguidelines}
  \item \textbf{Follow the shot plan.} Use the specified setting, framing, and camera movement to show each key action and its final visual state. Keep character appearance and key props consistent across shots.
  \item \textbf{Depict the personalized narrative.} Build the story around the scripted protagonist's goal, conflict, and actions. Integrate footage-grounded game elements as objects, actions, or transition cues within the story. Limit depicted controls, interface elements, and game responses to those supported by the footage evidence in the script.
  \item \textbf{Align audio with the visuals.} Follow the specified voiceover lines, language, and delivery style. Align spoken emphasis and sound effects with the corresponding on-screen actions.
  \item \textbf{Render the hook ending.} Follow the scripted position, framing, and motion of the transition cue. Make the cue clearly visible in the final shot before the cut to authentic gameplay footage.
\end{promptguidelines}
\promptfield{Output} Return a personalized hook video that follows the shot order, audiovisual directions, and transition requirements.
\end{gamehookprompt}

\newpage
\begin{gamehookprompt}{Visual Verification}
\promptfield{Input} Temporally ordered hook frames, opening frames from the selected gameplay excerpt, the group preference profile, and the shot plan and transition design from the structured ad script.
\promptfield{Task} Compare the rendered hook with the script and base each judgment on visible evidence in the sampled frames.
\promptfield{Verification guidelines}
\begin{promptguidelines}
  \item \textbf{Check script alignment.} Check whether the planned narrative and key actions are visible and whether the actions follow the intended shot order. Cite the frame or frames supporting each judgment.
  \item \textbf{Check visual consistency.} Compare game-related elements with the footage-grounded descriptions in the script. Check the ending cue’s position and motion across hook frames. Compare the hook ending with the gameplay opening frames to assess visual continuity.
  \item \textbf{Locate discrepancies and gaps in the evidence.} Flag unplanned game interfaces or text and severe artifacts such as black or frozen frames. Identify the affected shot or script requirement and cite the relevant frames. When the sampled frames are insufficient to verify a requirement, specify what visual evidence is missing.
\end{promptguidelines}
\promptfield{Output} Report which requirements were met, missed, or could not be verified. Include the relevant frame IDs and brief reasons.
\end{gamehookprompt}

\begin{gamehookprompt}{Instruction Refinement}
\promptfield{Input} The original generation instructions, the structured ad script, and visual verification feedback.
\promptfield{Task} Revise the generation instructions for the shots affected by the verification findings.
\promptfield{Refinement guidelines}
\begin{promptguidelines}
  \item \textbf{Identify the shots that need revision.} Map each confirmed discrepancy to the unmet script requirement and the affected shot.
  \item \textbf{Convert feedback into generation instructions.} For each affected shot, specify what should appear, when it should appear, and what must be visible by the end of the shot. Specify the changes to the objects, actions, framing, or camera movement as appropriate.
  \item \textbf{Preserve the narrative and handoff.} Retain the shot requirements already met, the narrative order, and the gameplay in-point. When revising the ending, specify the position, framing, or action state that the transition cue should reach before the cut to gameplay.
\end{promptguidelines}
\promptfield{Output} Return updated instructions that can be passed directly to the video generator, with the changes specified for each affected shot.
\end{gamehookprompt}

\subsection{Composition Agent}
The Composition Agent connects the generated hook to the selected authentic gameplay footage on the timeline specified in the structured ad script.

\begin{gamehookprompt}{Composition Specification}
\promptfield{Inputs} The generated hook, selected authentic gameplay recording, and structured ad script.
\promptfield{Gameplay excerpt} The in-point in the source recording and the playback duration of the gameplay segment.
\promptfield{Final timeline} The intervals occupied by the hook, transition, and gameplay segments in the final ad. Gameplay begins after the retained hook and transition durations.
\promptfield{Narration} Narration text, timestamps, and the voice reference.
\promptfield{Subtitles and CTA} Subtitle text and timestamps, and the CTA copy, styling, and display timing.
\promptfield{Tools} OpenCV deterministically renders a transition from the hook’s ending frames to the first frame of the selected gameplay excerpt, using the duration specified in the script. Qwen3-TTS-12Hz-1.7B-Base~\cite{qwen3_tts} synthesizes gameplay narration from the scripted text using speech from the hook as a voice reference. FFmpeg normalizes the soundtrack loudness and muxes the audio with the rendered video.
\promptfield{Output} The final game ad with synchronized audio and visuals.
\end{gamehookprompt}

\clearpage
\endgroup